\DocumentMetadata{testphase=new-or-1}
\documentclass{article}

\usepackage{arxiv}

\usepackage[utf8]{inputenc} 
\usepackage[T1]{fontenc}    
\usepackage{hyperref}       
\usepackage{url}            
\usepackage{booktabs}       
\usepackage{amsfonts}       
\usepackage{amsmath}
\usepackage{amssymb}
\usepackage{nicefrac}       
\usepackage{microtype}      
\usepackage{lipsum}		
\usepackage{graphicx}
\usepackage{natbib}

\usepackage{doi}

\usepackage{cancel}
\usepackage{multirow}
\usepackage{multicol}
\usepackage{enumitem}
\usepackage{placeins}
\usepackage{subcaption}
\usepackage{float}
\usepackage{wrapfig}

\usepackage{amsmath,amsfonts,bm}

\def\eqref#1{equation~\ref{#1}}

\def\1{\bm{1}}

\DeclareMathAlphabet{\mathsfit}{\encodingdefault}{\sfdefault}{m}{sl}
\SetMathAlphabet{\mathsfit}{bold}{\encodingdefault}{\sfdefault}{bx}{n}

\newcommand{\R}{\mathbb{R}}

\DeclareMathOperator*{\argmax}{arg\,max}

\usepackage{amsthm}
\usepackage{mathtools}
\usepackage{bm}
\usepackage{algorithm}
\usepackage{algpseudocode}
\usepackage{xcolor}         
\usepackage{algorithmicx}
\usepackage{tabularx}
\usepackage{array}
\usepackage{tikz}
\usepackage{pdflscape}

\date{}

\renewcommand{\headeright}{ }
\renewcommand{\undertitle}{ }
\renewcommand{\shorttitle}{FARRMAC: Fast Approximate Runtime Robustness Metric with Adversarial Calibration}

\hypersetup{
pdftitle={FARRMAC: Fast Approximate Runtime Robustness Metric with Adversarial Calibration},
pdfauthor={Moritz Zink, Daniel Autenrieth, Martin Schön, Eric Sax},
pdfkeywords={Runtime monitoring, Deep Neural Networks, Conformal Prediction, Adversarial Robustness, Image Classification, Failure Prediction, Decision Boundaries},
}

\title{FARRMAC: Fast Approximate Runtime Robustness Metric with Adversarial Calibration}

\author{%
  Moritz Zink \\
   Karlsruhe Institute of Technology (KIT) \\
   \texttt{moritz.zink@kit.edu} \\ \AND
     Daniel Autenrieth \\
    Tilburg University \\
  \texttt{d.autenrieth@tilburguniversity.edu} \\ \AND
     Martin Schön \\
    Karlsruhe Institute of Technology (KIT) \\
   \texttt{martin.schoen@partner.kit.edu} \\ \AND
     Eric Sax \\
    Karlsruhe Institute of Technology (KIT) \\
   \texttt{eric.sax@kit.edu} \\
}

\usetikzlibrary{arrows.meta,positioning,fit,backgrounds}

\newcolumntype{L}[1]{>{\raggedright\let\newline\\\arraybackslash\hspace{0pt}}p{#1}}
\newcolumntype{C}[1]{>{\centering\let\newline\\\arraybackslash\hspace{0pt}}p{#1}}
\newcolumntype{R}[1]{>{\raggedleft\let\newline\\\arraybackslash\hspace{0pt}}p{#1}}

\DeclarePairedDelimiter{\norm}{\lVert}{\rVert}
\DeclareMathOperator*{\Quantile}{Quantile}

\newcommand{\inner}[2]{\langle #1, #2\rangle}
\newcommand{\dstar}{t^{*}}
\newcommand{\dstarnull}{t^{*}_{0}}
\newcommand{\grad}{\nabla_{\!x}}
\newcommand{\Ball}{\mathcal{B}}

\newcommand{\no}{--}
\newcommand{\cidx}{q}          
\newcommand{\sev}{v}           
\newcommand{\sevlevels}{V_q}  
\newcommand{\spearman}{r_s}    
\newcommand{\windowsize}{w_{\mathrm{window}}}

\newcommand{\linearperturbation}{\delta_{c}}
\newcommand{\attackperturbation}
{\delta^{\mathcal{A}}}
\makeatletter
\newcommand{\evalitem}[1]{\item[\textbf{#1}]\phantomsection\def\@currentlabel{#1}}
\makeatother

\newcommand{\FABSteps}{N_{\mathrm{it}}^{\mathrm{FAB}}}   
\newcommand{\FABRestarts}{N_{\mathrm{re}}^{\mathrm{FAB}}}
\newcommand{\PGDSteps}{N_{\mathrm{it}}^{\mathrm{PGD}}}   
\newcommand{\PGDRestarts}{N_{\mathrm{re}}^{\mathrm{PGD}}}
\newcommand{\PGDStep}{\eta_{\mathrm{PGD}}}               
\newcommand{\interpolationsteps}{N_G}                    
\newcommand{\bisectionsteps}{N_B}                        

\theoremstyle{plain}
\newtheorem{satz}{Theorem}

\newtheorem{proposition}{Proposition}

\theoremstyle{definition}
\newtheorem{definition}{Definition}
\newtheorem{annahme}{Assumption}
\theoremstyle{remark}
\newtheorem{bemerkung}{Remark}

\renewcommand{\eqref}[1]{(\ref{#1})} 
\begin{document}
\maketitle
\begin{abstract}
Runtime monitors for deep perception classifiers, like in autonomous vehicles, typically read the output distribution and report a confidence, energy, or out-of-distribution score. These scores are functions of the logits at the current frame. Two frames can therefore carry similar logits, and so similar scores, while one of them sits far closer to a class change than the other, and neither score names a unit in which that distance could be stated. Degradation moves the input, so the distance of interest lives in the input space. We introduce FARRMAC, a runtime monitor that measures it there. For every frame it divides the logit margin by the local margin-gradient norm, at the cost of one additional backward pass, and obtains a first-order estimate of the $L_2$ distance from the current input to the nearest decision boundary. Split conformal prediction calibrates this estimate against an offline nearest-$L_2$ attack on held-out clean data and yields a distribution-free finite-sample guarantee: with probability at least $1-\alpha$, $\dstar(x)/s$ does not exceed the radius that the reference attack measures on a fresh input. Because the attack-measured radius upper-bounds the true boundary distance, the guarantee is relative to the reference rather than to the exact radius, and we quantify how far the reference lies from a minimum-norm attack. Across nine synthetic corruptions and five classifiers on GTSRB and CIFAR-100, the metric predicts from the clean frame alone which inputs fail first, leading all six label-free baselines on every CIFAR-100 corruption type by $0.17$ to $0.29$ Spearman, and tracks correctness under structured and weather corruptions within a 30\,FPS (33\,ms) budget. The calibrated factor is narrow and architecture-stable on GTSRB, between $1.52$ and $1.65$, but reaches $24$ on CIFAR-100 and varies with architecture, so it must be re-established per deployment setting.
\end{abstract}

\section{Introduction and Motivation}

\begin{figure}[h!]
\centering
\includegraphics[width=\columnwidth]{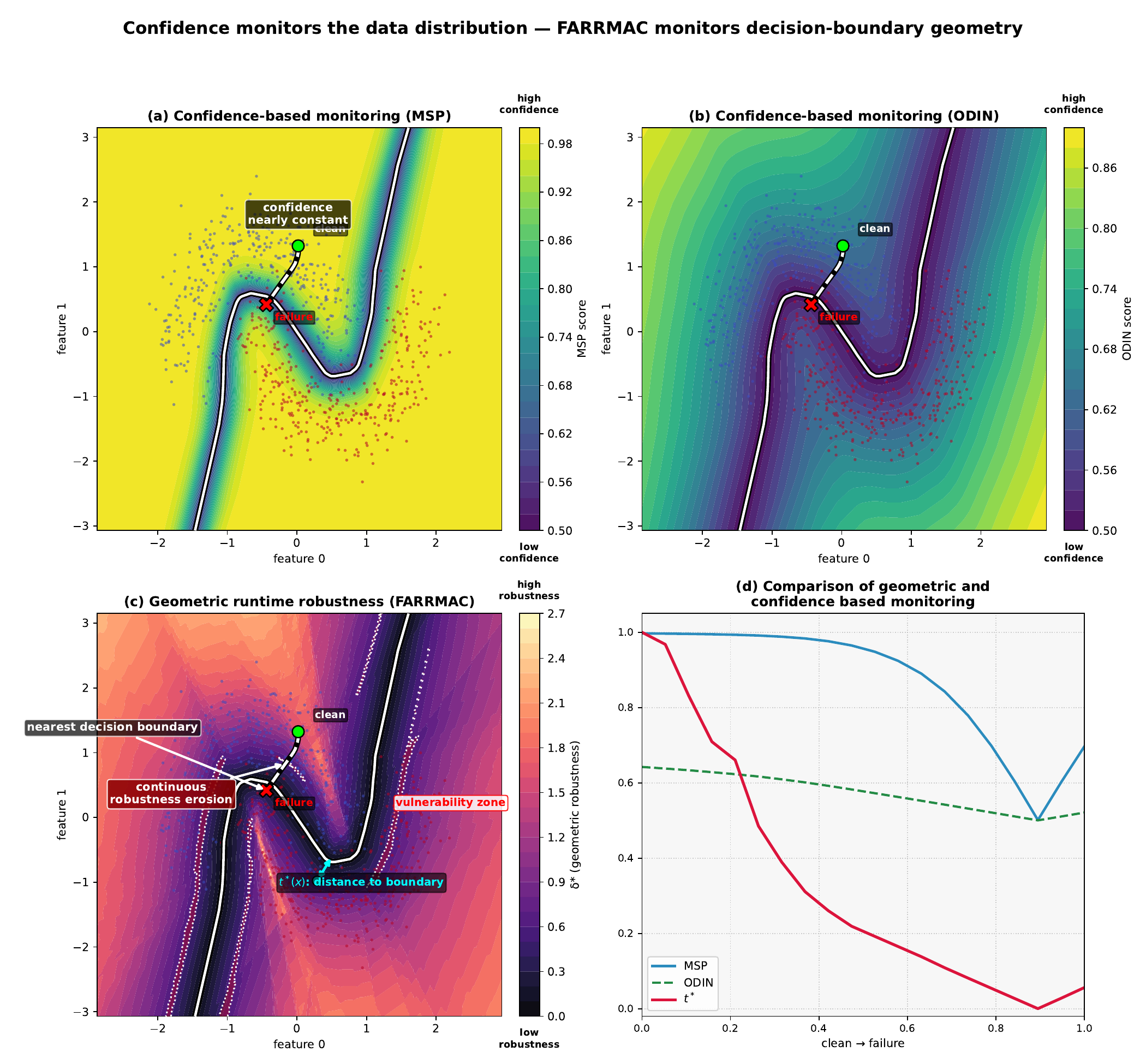}
\caption{Why confidence is not robustness. A sample undergoing gradual environmental degradation (white trajectory) approaches the decision boundary while remaining inside the training distribution. Confidence-based monitors (MSP and ODIN, panels a,b) remain largely saturated until the decision boundary. In contrast, the proposed geometric runtime robustness measure (FARRMAC, panel c) decreases continuously with the distance to the nearest decision boundary, exposing the vulnerability zone before misclassification occurs. Panel (d) traces the three scores along the trajectory from the clean frame to the failure point, where the degradation becomes visible in $\dstar$ far earlier and more gradually than in the confidence scores.}
\label{fig:motivation}
\end{figure}

Deep perception classifiers in real-world applications such as automated vehicles, robotics, or machine vision must keep working safely if the visual world degrades. Rain, fog, glare, motion, and sensor noise do not remove an object from the scene, but they erode the evidence the network relies on for its classification. A traffic sign that remains legible to a human driver can therefore already sit close to a class change for the network, and a perception stack that reports only a confidence value has no unit in which to state how close. Figure~\ref{fig:motivation} shows the effect that motivates this work. As a sample drifts under increasing degradation while remaining inside the training distribution, its confidence-based scores (maximum softmax probability \citep{hendrycks2017baseline} and ODIN \citep{liang2018enhancing}, panels a and b) stay saturated almost until the prediction flips, whereas its geometric distance to the nearest decision boundary shrinks steadily and early (panel c).

Confidence, energy, and out-of-distribution (OOD) scores answer whether an input is atypical of the training distribution. A distinct question is \textit{how far} the current input is from being misclassified. The two are complementary: progressive corruption of an input exposes a regime in which a frame is still typical of $P_{\mathrm{train}}$ yet already close to a boundary, so OOD scoring alone can leave this vulnerable zone unflagged. Adversarial example generation targets this same region through gradient-based methods \citep{moosavi2016,madry2018towards}, but is not itself suitable as a runtime scoring method for robustness. Sound certification of the same quantity is possible offline via complete verifiers, bound propagation, or randomized smoothing \citep{cohen2019certified,hein2017formal,weng2018clever}, but these methods trade real-time tractability for soundness and are not designed to run per-frame at deployment (Section~\ref{sec:relatedwork}). The same gap appears within the logit-based scores themselves, and not only between them and out-of-distribution detection. Maximum softmax probability and predictive entropy are functions of the logits at $x_0$ alone, so they carry no information about how quickly those logits change when the input moves. Two frames whose logits agree receive the same score even when a small input perturbation flips one of them and a large one is needed for the other.

We propose FARRMAC (\textbf{F}ast \textbf{A}pproximate \textbf{R}untime \textbf{R}obustness \textbf{M}etric with \textbf{A}dversarial \textbf{C}alibration), built on this second signal. Dividing the margin by the local margin-gradient norm supplies exactly that missing factor, which places the resulting quantity in the input space, the space in which corruption acts. For every frame, FARRMAC computes in a single backward pass a first-order estimate $\dstar(x)$ of the $L_2$ distance from the current input to the nearest decision boundary. We calibrate it via split conformal prediction \citep{vovk2005,angelopoulos2023gentle} against a nearest-$L_2$ attack on held-out clean data, which serves as an empirical upper-bound reference for the true boundary distance. With probability at least $1-\alpha$, $\dstar(x)/s$ does not exceed the radius that the attack measures. This is a statement relative to the attack and not a certificate of robustness (Remark~\ref{rem:caveat}). A downstream safety layer can compare the resulting value against an operational budget. The geometric core of $\dstar$ is the single-step DeepFool linearisation \citep{moosavi2016}. DeepFool uses it to construct adversarial examples, whereas we evaluate it on the observed frame as a runtime-synchronous distance estimate. Unlike certified methods, $\dstar$ carries no soundness guarantee on individual frames; the conformal calibration gives a finite-sample guarantee on the calibrated ratio instead, which is the trade we make for real-time operation.

We evaluate FARRMAC with five encoder architectures, including a $\beta$-VAE and a Swin Transformer, on GTSRB and CIFAR-100 under nine synthetic corruptions. To assess the choice of calibration reference, we also measure how much closer the Fast Adaptive Boundary attack \citep[FAB;][]{croce2020fab} finds the decision boundary than PGD. The conformal guarantee holds on clean data relative to the PGD attack. On corrupted frames, we evaluate $\dstar$ empirically, both as a predictor of later failure and as a monitor of the current prediction's correctness.

Our contributions are threefold.
\begin{itemize}
\item \textbf{A conformally calibrated geometric runtime monitor.} We introduce an online monitor reporting a per-frame boundary-distance
  estimate with a distribution-free finite-sample coverage guarantee against an attack reference (Theorem~\ref{satz:coverage}), positioned as a real-time complement to offline certification. The guarantee is relative to the reference attack, and we quantify how far that reference sits from a sharper one (Section~\ref{sec:res_conserv}).

\item \textbf{Why the input-space normalisation matters.} The logit margin on its own is a quantity the logit-based baselines already see. Dividing it by $\norm{\grad(f_k-f_j)}_2$ turns it into a per-sample estimate of the distance in the space corruption acts on, which is what makes a coverage statement meaningful for the individual frame. The alternative denominator $\norm{\grad f_k}_2$, obtained by substituting the top-1 gradient norm for the local Lipschitz constant in the bound of Proposition~\ref{prop:halfmargin}, accounts only for the variation of the predicted logit and ignores how the competing logit moves under the same perturbation. Proposition~\ref{prop:anti} shows when the margin-gradient denominator is the larger of the two, and Table~\ref{tab:ablation_radius} shows that $\dstar$ accordingly requires the smaller safety factor on each model and dataset in our pool. Section~\ref{sec:res_ablation} compares $\gamma$, $\dstarnull$ and $\dstar$ on the downstream metrics, where the denominator improves the distance estimate at a small cost in concurrent AUROC.

\item \textbf{Predictive and concurrent failure detection.} Evaluated on the undistorted frame, the metric orders which inputs fail first, and on CIFAR-100 it outperforms the six label-free baselines on each corruption type. On the corrupted frame, the picture is mixed. On GTSRB, the best logit-based scores separate correct from incorrect predictions slightly better. On CIFAR-100, $\dstar$ leads under structured and weather corruptions on at least five of the six types for four of the five models, whereas logit-based scores and reconstruction error lead under pixel-level noise.
\end{itemize}

\section{Related Work}
\label{sec:relatedwork}

\paragraph{Adversarial and non-adversarial robustness.} The susceptibility of neural classifiers to imperceptible input perturbations was first exposed by \citet{szegedy2014} and \citet{goodfellow2015explaining}, and a large body of attack methods now estimates the minimal perturbation that flips a prediction: the first-order DeepFool linearisation \citep{moosavi2016}, the optimisation-based Carlini--Wagner attack \citep{carlini2017towards}, projected gradient descent \citep{madry2018towards} and its reliable successors AutoAttack and the minimum-norm FAB attack \citep{croce2020reliable,croce2020fab}. The minimal-flip distance these attacks approximate is precisely the local robustness radius $\rho(x_{0})$ of Definition~\ref{def:robustheit}, but realised as an \emph{upper} bound, since every observed flip is a feasible class change. We exploit this property by using nearest-$L_2$ attacks as the reference against which the surrogate is conformalised, evaluating PGD and FAB as references in particular. 

A separate strand addresses robustness not to adversarial but to non-adversarial, realistic corruptions, conventionally measured by post-hoc accuracy degradation on benchmark suites such as ImageNet-C/CIFAR-C \citep{hendrycks2019benchmarking,geirhos2018generalisation}. Our corruption testbench (Section~\ref{sec:experiments}) adopts this benchmark methodology. The operational difference is that accuracy-degradation curves require ground-truth labels and are therefore an offline evaluation device, whereas FARRMAC supplies a label-free, per-frame signal that tracks the same degradation at runtime.

\paragraph{Verification.} A complementary line of work establishes \emph{sound} lower bounds on $\rho$. Complete verifiers based on SMT or branch-and-bound \citep{katz2017,GrimmNumerical} decide robustness exactly but scale exponentially, while incomplete bound-propagation methods such as CROWN \citep{zhang2018efficient} and interval bound propagation \citep{gowal2019effectiveness}, local-Lipschitz lower bounds \citep{hein2017formal,weng2018clever}, and randomised smoothing \citep{cohen2019certified} trade tightness for tractability. The margin-over-local-Lipschitz bound of \citet{hein2017formal} directly motivates our Proposition~\ref{prop:halfmargin}. All of these target offline certification and exceed the computational budget of real-time perception. FARRMAC therefore deliberately forgoes soundness: $\dstar$ is a first-order \emph{estimate} (Remark~\ref{rem:keinschranke}) whose residual error is absorbed by a conformal safety factor. Certified lower bounds and attack-measured upper bounds bracket $\rho$ from either side. We calibrate against the upper side because \eqref{eq:ratio} requires a single reference per input, and we quantify the sensitivity to that choice by comparing two upper-bound references, leaving the remaining gap to $\rho$ open (Section~\ref{sec:res_conserv}).

\paragraph{Out-of-distribution detection and failure prediction.} This operational gap extends to classical out-of-distribution (OOD) detection, which flags inputs leaving the training manifold \citep{hendrycks2017baseline, liang2018enhancing, lee2018simple, liu2020energy, huang2021importance, lu2025ood}. These methods estimate input atypicality.  FARRMAC complements OOD detection by monitoring the geometric boundary distance $\dstar$ instead of density-space atypicality. 

Closer to our concurrent monitor is label-free failure prediction, where selective classification \citep{geifman2017selective}, the softmax baseline \citep{hendrycks2017baseline}, auxiliary confidence networks such as ConfidNet \citep{corbiere2021confidnet}, and the softmax/gradient statistics of DOCTOR \citep{granese2021doctor} rank predictions by reliability without labels; see \citet{jaeger2023call} for a critical overview of this area. While these scores are predominantly confidence- or feature-space constructs, $\dstar$ measures an explicit input-space geometric distance to the decision boundary to track per-frame correctness under corruption.

In the safety-engineering literature, these concepts appear as runtime monitors that observe a deployed perception network and raise an alarm on unreliable frames \citep{schotschneider2025runtime}. Existing monitors are typically based on neuron-activation patterns \citep{cheng2021provably,cheng2023runtime}, or embedding-space OOD distances \citep{hashemi2023runtime}, whereas test-time-adaptation methods instead attempt to repair the model online \citep{come2025,tapt2025,spectrall2026,fpgaedge2025}. Most of these monitors issue a binary alarm. FARRMAC adds a continuous, attack-calibrated boundary-distance score to this toolbox, which is deterministic and requires only a single backward pass.
\paragraph{Conformal prediction.} Finally, we turn the geometric estimate into a quantity with finite-sample coverage using split conformal prediction \citep{vovk2005,lei2018,angelopoulos2023gentle}, calibrated against an adversarial reference on clean, correctly-classified data. Beyond set-valued prediction, distribution-free risk control \citep{bates2021rcps,angelopoulos2024conformal,angelopoulos2024rcps} permits a monitor threshold to be tuned to a target false-negative rate once labelled calibration data from the deployment distribution are available, a natural extension of the present calibration (Section~\ref{sec:monitor}). Our use differs from the standard setting in that the nonconformity score~\eqref{eq:ratio} is the ratio between the surrogate and the radius found by an attack. Calibration therefore yields a single scalar safety factor, and no prediction set is constructed. As with any split-conformal guarantee, this factor transfers with its stated coverage only under exchangeability with the calibration distribution (see Section~\ref{sec:methodik}). Conformal prediction has also been applied to certified runtime monitoring of temporal-logic specifications \citep{runtimelogic2026}, whereas we calibrate a per-frame geometric quantity of the classifier itself.

Across these families, no existing runtime signal is simultaneously per-frame, label-free, and expressed as a calibrated $L_2$ distance in the input space: formal verification supplies the distance and the guarantee but is offline, whereas confidence and out-of-distribution scores are per-frame and label-free but unit-free and measured in the output space.

\section{Method}
\label{sec:methodik}

\subsection{Setup and Notation}
\label{sec:setup}
Let $f_{\theta}\colon \mathcal{X}\subseteq\R^{d}\to\R^{C}$ be a classifier with logit output $f_{\theta}(x)=\big(f_{1}(x),\dots,f_{C}(x)\big)$, implemented as a composition $f_{\theta}=h\circ \mathrm{enc}$ consisting of an encoder $\mathrm{enc}$ with a latent space $\R^{d_z}$ and a classification head $h$. The prediction is defined as $k(x)=\argmax_{c\in\{1,\dots,C\}} f_{c}(x)$. For an input point $x_{0}$ with $k\coloneqq k(x_{0})$, let $j\coloneqq\argmax_{c\neq k} f_{c}(x_{0})$ denote the runner-up class, and let
\begin{equation}
\gamma(x_{0}) \;=\; f_{k}(x_{0}) - f_{j}(x_{0}) \;\ge\; 0
\label{eq:margin}
\end{equation}
be the margin in the \emph{logit} space. For a competing class $c\neq k$, we write
$\gamma_{c}(x_{0})=f_{k}(x_{0})-f_{c}(x_{0})$ for the pairwise margin.
All norms denote the Euclidean norm $\norm{\cdot}_{2}$ in the input space, and $\Ball_{\varepsilon}(x_{0})=\{x:\norm{x-x_{0}}_{2}\le \varepsilon\}$.

The margin is formed directly on the logits (no softmax). Since $\argmax$ is invariant under strictly monotonic transformations such as the softmax, the top-1 and top-2 indices coincide in both spaces, and the logit difference has the advantage of being numerically more stable and not saturating. Note that $\gamma$ alone is still a logit-space quantity. Dividing it by the local margin-gradient norm \eqref{eq:dstar} yields $\dstar$. We call $\dstar$ a geometric quantity in the narrow sense that it is a length in the input space $\mathcal{X}$, measured in the same $L_2$ units in which a corruption displaces the frame. Distance and geometry coincide here because what $\dstar$ measures is the separation between the current input and the set on which the prediction changes.

$\dstar(x)$ can be computed at runtime and supports two uses. The first is a \emph{first-order distance estimation}: $\dstar(x)$ approximates the radius of the largest $L_2$ ball around $x$ within which the model decision remains constant. Divided by the calibrated factor $s$ (Section~\ref{sec:konform}), it becomes a quantity whose coverage is controlled relative to an attack reference. The second is a \emph{runtime-synchronous correctness monitor}: the same score is computed as $\dstar(x_t)$ on the frame $x_t$ at time step $t$, which may be degraded by environmental conditions, and serves as a decision statistic whose threshold is an operational budget (Section~\ref{sec:monitor}). Both uses share the same computation and calibration and differ only in their downstream decision rule. The scope of the coverage guarantee under distribution shift is discussed in Remark~\ref{rem:caveat}.

\begin{figure}[htb]
\centering
\resizebox{\textwidth}{!}{%
\begin{tikzpicture}[
  node distance=7mm and 7mm,
  box/.style={draw, rounded corners=2pt, align=center, inner sep=4pt,
              minimum height=11mm, minimum width=27mm, font=\small},
  dat/.style={box, fill=black!4},
  op/.style={box},
  res/.style={box, very thick},
  ar/.style={-{Stealth[length=2mm]}, thick}
]
\node[dat] (cal) {$\mathcal{D}_{\mathrm{cal}}$\\clean, correct};
\node[op, right=of cal] (dcal) {Alg.~\ref{alg:dstar}\\$\dstar(x_i)$};
\node[op, below=7mm of dcal] (att) {reference attack\\$t^{\mathcal{A}}(x_i)$};
\node[op, right=of dcal] (ratio) {$R_i=\dstar(x_i)/t^{\mathcal{A}}(x_i)$\\(\ref{eq:ratio})};
\node[res, right=of ratio] (s) {$s=\Quantile_{1-\alpha}$\\(\ref{eq:s})};

\draw[ar] (cal) -- (dcal);
\draw[ar] (cal.south) |- (att.west);
\draw[ar] (dcal) -- (ratio);
\draw[ar] (att.east) -| (ratio.south);
\draw[ar] (ratio) -- (s);

\node[dat, anchor=north west] (frame)
      at ([yshift=-16mm]att.south -| cal.west) {frame $x_t$\\(degraded)};
\node[op, right=of frame] (fwd) {forward pass\\$y=h(\mathrm{enc}(x_t))$};
\node[op, right=of fwd] (bwd) {backward pass\\$\gamma,\ \grad(f_k-f_j)$};
\node[op, right=of bwd] (dt) {$\dstar(x_t)$\\(\ref{eq:dstar})};
\node[res, right=of dt] (mon) {$\dstar/s\ <\ \varepsilon_{\mathrm{op}}$\\ alarm (\ref{eq:monitor})};

\draw[ar] (frame) -- (fwd);
\draw[ar] (fwd) -- (bwd);
\draw[ar] (bwd) -- (dt);
\draw[ar] (dt) -- (mon);
\draw[ar, dashed] (s.south) -- ++(0,-9mm) -| (mon.north);

\begin{scope}[on background layer]
  \node[fit=(cal)(att)(s), draw, dashed, rounded corners, inner sep=5pt]
        (offlinebox) {};
  \node[fit=(frame)(mon), draw, dashed, rounded corners, inner sep=5pt]
        (onlinebox) {};
\end{scope}
\node[overlay, font=\small\itshape, anchor=south west] at (offlinebox.north west) {offline, once per model};
\node[overlay, font=\small\itshape, anchor=north west] at (offlinebox.west |- onlinebox.south) {online, per frame, $\le 33$\,ms};
\path ([yshift=-0.5cm]current bounding box.south);
\path ([yshift=0.5cm]current bounding box.north);
\end{tikzpicture}}

\caption{The two stages of FARRMAC. The offline stage calibrates the scalar $s$ against a reference attack on held-out clean data. The online stage evaluates $\dstar$ on the current frame $x_t$ and compares $\dstar/s$ against the operational budget $\varepsilon_{\mathrm{op}}$. Only $s$ (dashed arrow) passes from the offline to the online stage.}
\label{fig:pipeline}
\end{figure}
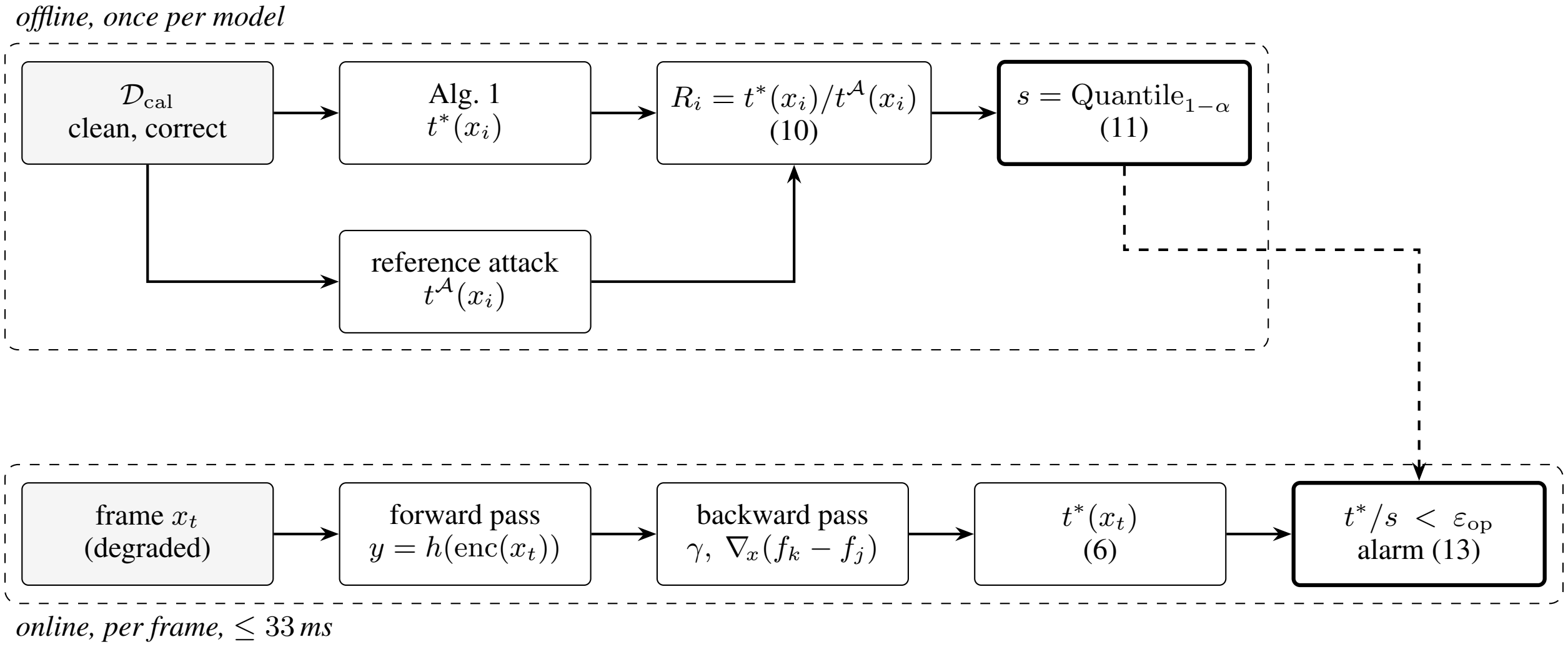

Figure~\ref{fig:pipeline} shows the offline calibration of $s$ and the per-frame evaluation that uses it. In the following sections we first derive $\dstar$ and its denominator correction, then calibrate it against a reference attack, and finally define the monitor that consumes it.

\subsection{Exact Local Robustness}

\begin{definition}[Local Robustness]
\label{def:robustheit}
The local robustness radius of an input point $x_{0}$ is defined as 
\begin{equation}
\rho(x_{0}) \;=\; \sup\Big\{\varepsilon\ge 0 \;\Big|\;
\forall x\in\Ball_{\varepsilon}(x_{0}):\; k(x)=k(x_{0})\Big\}.
\label{eq:rho}
\end{equation}
\end{definition}

The radius $\rho(x_{0})$ is the exact distance from $x_{0}$ to the nearest decision boundary. Its direct determination requires formal verification \citep{katz2017} or iterative nearest-boundary search, and scales poorly with the network size; both approaches are unsuitable for runtime execution. Our goal is a single-backward-pass approximation.

\subsection{Lipschitz Bound and First-Order Surrogate}
\label{sec:firstorder}

\begin{annahme}[Local Lipschitz Continuity]
\label{ass:lipschitz}
Each logit component $f_{c}$ is $L$-Lipschitz continuous with respect to $\norm{\cdot}_{2}$ on a neighborhood of $x_{0}$, i.\,e., there exists $L>0$ such that $\lvert f_{c}(x)-f_{c}(x_{0})\rvert \le L\,\norm{x-x_{0}}_{2}$ for all $x$ in this neighborhood and all $c$.
\end{annahme}

Assumption~\ref{ass:lipschitz} is satisfiable for neural networks, as they are compositions of layer-wise Lipschitz-continuous operations with finite weight matrices and therefore possess a finite global bound \citep{szegedy2014}.

\begin{proposition}[Half-Margin Bound]
\label{prop:halfmargin}
Under Assumption~\ref{ass:lipschitz}, it holds that
\begin{equation}
\begin{split}
\norm{x-x_{0}}_{2} \,<\, \frac{\gamma(x_{0})}{2L}
\;\;\Longrightarrow\;\; k(x)=k(x_{0}) \\
\text{and in particular }
\rho(x_{0}) \,\ge\, \frac{\gamma(x_{0})}{2L}.
\end{split}
\label{eq:halfmargin}
\end{equation}
\end{proposition}

\begin{proof}[Proof of Proposition~\ref{prop:halfmargin}]
Let $\norm{x-x_{0}}_{2}=t$. For any competing class $c\neq k$, it follows from Assumption~\ref{ass:lipschitz} that $f_{k}(x)\ge f_{k}(x_{0})-Lt$ and $f_{c}(x)\le f_{c}(x_{0})+Lt$, and thus:
\[
f_{k}(x)-f_{c}(x)\ge \gamma_{c}(x_{0})-2Lt \ge \gamma(x_{0})-2Lt.
\]
For $t<\gamma(x_{0})/(2L)$, the right-hand side is strictly positive, making $k$ the unique maximizer and thus $k(x)=k$. Taking the supremum yields the radius bound.
\end{proof}

Since the global constant $L$ of deep networks is uncomputable and its estimation requires hundreds of gradient evaluations \citep{weng2018clever}, we replace it by the \emph{local gradient norm} as a first-order estimate of the local Lipschitz constant, $L_{\mathrm{local}}\approx\norm{\grad f_{k}(x_{0})}_{2}$, and drop the factor of $2$ (absorbed by the linearisation in \eqref{eq:dstar}). This gives the uncorrected single-logit surrogate, computable with a single backward pass:

\begin{equation}
\dstarnull(x_{0}) \;=\; \frac{\gamma(x_{0})}{\norm{\grad f_{k}(x_{0})}_{2}}.
\label{eq:dstar0}
\end{equation}

\begin{bemerkung}
\label{rem:keinschranke}

$\dstarnull$ is a first-order estimate, \emph{not} a conservative lower bound of
$\rho$. Replacing the local Lipschitz constant by a single-logit gradient and
omitting the factor of $2$ both void the guarantee of
Proposition~\ref{prop:halfmargin}.
\end{bemerkung}

\subsection{Denominator Correction: Margin Gradient}
\label{sec:korrektur}

The decisive quantity for a class change is not $f_{k}$ itself, but the \emph{margin function} $m_{c}(x)=f_{k}(x)-f_{c}(x)$ with respect to the respective competing class. The pairwise decision hyperplane is $\mathcal{H}_{c}=\{x:m_{c}(x)=0\}$. Linearizing $m_{c}$ around $x_{0}$,
\begin{equation}
m_{c}(x_{0}+\delta) \;\approx\; \gamma_{c}(x_{0}) + \inner{\grad m_{c}(x_{0})}{\delta},
\label{eq:linearisierung}
\end{equation}
gives the smallest perturbation vector that zeroes the linearised margin, $\linearperturbation=-\gamma_{c}(x_{0})\,\grad m_{c}(x_{0})/\norm{\grad m_{c}(x_{0})}_{2}^{2}$, of length $\norm{\linearperturbation}_{2} = \gamma_{c}(x_{0})/\norm{\grad m_{c}(x_{0})}_{2}$. Taking the minimum over all competing classes gives the first-order distance to the nearest boundary and defines the corrected metric \eqref{eq:dstar}. In the implementation, a small constant $\varepsilon_{\mathrm{stab}}=10^{-12}$ is added to the denominator for numerical stability.

\begin{equation}
\label{eq:dstar}
\begin{split}
\dstar(x_{0}) &\;=\; \min_{c\neq k}\; \frac{\gamma_{c}(x_{0})}{\norm{\grad\big(f_{k}-f_{c}\big)(x_{0})}_{2}}, \\
&\text{which in the top-2 case reduces to} \\
\dstar(x_{0}) &\;=\; \frac{\gamma(x_{0})}{\norm{\grad\big(f_{k}-f_{j}\big)(x_{0})}_{2}}.
\end{split}
\end{equation}

Equation~\eqref{eq:dstar} is not completely new and has two independent lineages. It is the single-step instance of the DeepFool geometry~\citep{moosavi2016}, and it is the linearised boundary-distance construction of \citet{elsayed2018}, who derive it from the same first-order argument and use it to define a large-margin training objective. \citet{jiang2019} evaluate the distance at intermediate representations and use it as a generalization predictor, not as a runtime distance at the input. We adopt the construction as the geometric core of \textsc{FARRMAC}. Our contribution is its use as a runtime-synchronous geometric score, calibrated against an attack reference (Sections~\ref{sec:konform} and \ref{sec:monitor}).

\begin{proposition}[Ordering of the Single-Logit and Margin-Gradient Denominators]
\label{prop:anti}
Let $a=\grad f_{k}(x_{0})$ and $b=\grad f_{j}(x_{0})$. Then
\begin{equation}
\begin{split}
\norm{a-b}_{2}^{2} = \norm{a}_{2}^{2} - 2\inner{a}{b} + \norm{b}_{2}^{2} \\
\norm{a-b}_{2} \ge \norm{a}_{2} \Longleftrightarrow \inner{a}{b} \le \tfrac{1}{2}\norm{b}_{2}^{2}.
\label{eq:reverseineq}
\end{split}    
\end{equation}
In particular, $\dstar(x_{0})\le \dstarnull(x_{0})$ holds as soon as
$\inner{\grad f_{k}}{\grad f_{j}}\le \tfrac{1}{2}\norm{\grad f_{j}}_{2}^{2}$.
Under this condition $\dstarnull$ is systematically the larger of the two estimates, so it is the more permissive one whenever the true radius lies at or below it.
\end{proposition}

\begin{proof}[Proof of Proposition~\ref{prop:anti}]
The identity is the polarization identity. The equivalence follows by substituting and solving $\norm{a-b}_{2}^{2}\ge\norm{a}_{2}^{2}$ for $\inner{a}{b}$. Since $\gamma(x_{0})\ge 0$ and both metrics share the identical numerator, the ordering of the denominators reverses for the quotients.
\end{proof}

This sufficient condition is typically satisfied near the decision boundary: a perturbation direction that decreases $f_{k}$ will simultaneously increase $f_{j}$, so $\grad f_{j}$ is oriented opposite to the gradient $\grad f_{k}$ ($\inner{a}{b}\le 0$). This motivates the correction in \eqref{eq:dstar}. Section~\ref{sec:res_ablation} reports the resulting gap between the two denominators and the violation rates each incurs, and ablates the denominator against the raw margin $\gamma$ on all downstream metrics.

\subsection{Decomposition of the Residual Error}
\label{sec:zerlegung}

The error of the naive surrogate factorises as
\begin{equation}
\frac{\dstarnull}{\rho}
=\underbrace{\frac{\dstarnull}{\dstar}}_{\text{gradient geometry}}\cdot
\underbrace{\frac{\dstar}{\rho}}_{\text{linearisation}}.
\label{eq:zerlegung}
\end{equation}

With $a=\grad f_{k}(x_{0})$, $b=\grad f_{j}(x_{0})$, $\theta=\angle(a,b)$ and
$r=\norm{b}_{2}/\norm{a}_{2}$, the first factor is
\begin{equation}
\frac{\dstarnull}{\dstar}
=\frac{\norm{a-b}_{2}}{\norm{a}_{2}}
=\sqrt{1-2r\cos\theta+r^{2}},
\label{eq:orientation}
\end{equation}
a purely local property of the two competing logit gradients, determined by their angle and their relative magnitude jointly. It exceeds one exactly when $r\ge 2\cos\theta$, which is the condition of Proposition~\ref{prop:anti} rewritten in these terms. The correction of \eqref{eq:dstar} removes this factor by construction.

However, the denominator correction has no effect on the second factor. On the one hand, this factor captures the curvature of the boundary surface between $x_0$ and the decision boundary, which is not taken into account in the first-order construction. On the other hand, it also includes (in the “Top-2” implementation, Section~\ref{sec:implementierung}) the competing classes that were not taken into account during minimization. Restricting the minimum to the top-2 pair can only increase the estimate, so this part of the error is one-sided and makes $\dstar$ less conservative. The curvature of the boundary surface along $\nabla m_{j}$, in contrast, has no fixed sign, so the true distance to the decision boundary can be both overestimated and underestimated (cf.\ Remark~\ref{rem:keinschranke}). We therefore propose a calibration factor (Section~\ref{sec:konform}) that absorbs both parts of this error.

\subsection[Conformal Calibration against a Nearest-L2 Reference]{Conformal Calibration against a Nearest-$L_2$ Reference}
\label{sec:konform}
The foundation for calibration against reference attacks is considering the uncertainty of $\dstar$ using Split Conformal Prediction \citep{vovk2005,lei2018,angelopoulos2023gentle}. Given an acceptable error rate, it provides prediction intervals with specific validity guarantees, without requiring any assumptions about the model or the distribution of the estimated value. Split conformal prediction requires a reserved calibration dataset $\{x_i\}_{i=1}^{n}$ (“split”), separate from the data used to train the model and \emph{exchangeable} with the test data, as well as a chosen \emph{non-conformity metric}. Exchangeability means that the joint distribution of calibration and test points is invariant under permutation, which holds in particular for i.i.d.\ draws. A simple nonconformity metric for the confidence of a regression would be the residual $R_i=\lvert{y_i - \hat{y}_i}\rvert$. When choosing the metric, it is essential that larger nonconformity values indicate a poorer fit. After specifying a significance level \(\alpha\), the residuals \(R_{i}\) are sorted in ascending order, and the critical threshold $s$ is obtained using the index \( \lceil (n+1)(1-\alpha)\rceil\). Under exchangeability, the score of a new test point is equally likely to take any rank among all $n+1$ scores, so that $R_{n+1}\le s$ holds for unknown test data with a probability of at least $1-\alpha$. This guarantee is marginal, as it holds on average across calibration and test samples, but not for every single input.

In the following, the nonconformity score \(R_{i}\) is the ratio of the first-order estimate to a radius measured by an attack $\mathcal{A}$. Let $\mathcal{A}$ be a nearest-$L_2$ attack that, for an input $x$, generates a perturbation vector $\attackperturbation(x)$ such that $k(x+\attackperturbation)\neq k(x)$, and let $t^{\mathcal{A}}(x)=\norm{\attackperturbation(x)}_{2}$. On the calibration sample $\mathcal{D}_{\mathrm{cal}}=\{x_{i}\}_{i=1}^{n}$, which is restricted to the subset in which a label flip was detected within the search window (inputs without changes are right-censored, Section~\ref{sec:exp_conserv}), we construct the nonconformity values as follows:
\begin{equation}
R_{i} \;=\; \frac{\dstar(x_{i})}{t^{\mathcal{A}}(x_{i})},
\qquad i=1,\dots,n.
\label{eq:ratio}
\end{equation}
For a target error level $\alpha\in(0,1)$, we set the safety factor to the finite-sample-corrected empirical quantile (Algorithm \ref{alg:kalib}):
\begin{equation}
s \;=\; \Quantile_{\,\lceil (n+1)(1-\alpha)\rceil / n}\big(\{R_{1},\dots,R_{n}\}\big).
\label{eq:s}
\end{equation}
We write $s_{\mathrm{cal}}$ for the factor \eqref{eq:s} obtained on
$\mathcal{D}_{\mathrm{cal}}$ and computed against the PGD reference. 

\begin{satz}[Coverage]
\label{satz:coverage}
Let $x_{1},\dots,x_{n},x_{n+1}$ be exchangeable draws from the clean input distribution, restricted to inputs for which $\mathcal{A}$ finds a flip within the search window. Then
\begin{equation}
\Pr\!\left[\;\frac{\dstar(x_{n+1})}{s} \,\le\, t^{\mathcal{A}}(x_{n+1})\;\right]
\;\ge\; 1-\alpha.
\label{eq:coverage}
\end{equation}
\end{satz}

\begin{proof}[Proof of Theorem~\ref{satz:coverage}]
The inequality $\dstar(x_{n+1})/s\le t^{\mathcal{A}}(x_{n+1})$ is equivalent to $R_{n+1}\le s$. By the choice in \eqref{eq:s}, $s$ is the $\lceil(n+1)(1-\alpha)\rceil$-th smallest of the $n$ calibration quotients. The standard coverage statement of split conformal prediction \citep{vovk2005,lei2018} for exchangeable quotients implies:
\[
\Pr[R_{n+1}\le s]\ge 1-\alpha \quad \text{.}
\]
\end{proof}

Theorem~\ref{satz:coverage} is a direct instance of the standard split-conformal guarantee \citep{vovk2005,angelopoulos2023gentle} applied to the ratio score \eqref{eq:ratio}; the substantive content is the relation between $t^{\mathcal{A}}$ and $\rho$ made precise in Remark~\ref{rem:caveat} below.

\begin{bemerkung}[Scope of the Guarantee]
\label{rem:caveat}
Equation~\eqref{eq:coverage} does not provide a direct statement about $\rho$, because the fact that $\dstar/s \le t^{\mathcal{A}}$ holds says nothing about whether $\dstar/s$ is below or above $\rho$. Whenever an attack causes a class change, it follows that $t^{\mathcal{A}}(x) \ge \rho(x)$. However, since the attack $\mathcal{A}$ examines only a limited set of directions and may terminate before reaching the optimum (and thus may not necessarily find the smallest required perturbation), this bound is generally strict, meaning that $t^{\mathcal{A}}$ represents only an empirical upper bound for $\rho$. Calibration using a denominator that overestimates $\rho$ therefore yields a factor that is smaller than what $\rho$ would require. Consequently, a class flip can still occur within a distance of $\dstar/s$ from the current input. The violation rate measured using $t^{\mathcal{A}}$ thus represents a lower bound on the violation rate relative to $\rho$. The size of the gap between $t^{\mathcal{A}}$ and $\rho(x)$ is a property of the attack (see Section~\ref{sec:res_conserv} in comparison with FAB).
Two further restrictions bound the coverage statement. If the score is calibrated using clean inputs and then applied to corrupted test data, calibration and test points are no longer exchangeable, so \eqref{eq:coverage} offers no guarantee for these cases. Furthermore, the calibration dataset is restricted (the reference attack finds a flip within the search window, and the model classifies the input correctly), whereas these restrictions cannot be applied to test data in practice.

\end{bemerkung}

Due to the limitations of the coverage, in the evaluation of $\dstar$ we focus on how well the score ranks predictions and tracks correctness under corruption (Section~\ref{sec:res_concurrent}). However, the limitations are quantified in terms of the volume of data excluded by the conditions (Section~\ref{sec:res_conserv}). A distribution-shift-aware extension of the coverage guarantee with respect to corrupted frames should therefore be investigated in future work (Section~\ref{sec:conclusion}). 
Alongside $s_{\mathrm{cal}}$ we report a worst-case counterpart $s_{\mathrm{req}}(\hat t) = \max_i \hat t(x_i)/ t^{\mathrm{LS}}(x_i)$ for $\hat t\in\{\dstarnull,\dstar\}$, the smallest factor that eliminates every violation on the sample under the line-search reference. We report $s_{\mathrm{req}}$ because it isolates the effect of the denominator correction of Section~\ref{sec:korrektur} at a fixed reference, which a quantile partly absorbs. However, because $s_{\mathrm{cal}}$ is an outlier-robust quantile, while $s_{\mathrm{req}}$ is a maximum against the weaker line search, their magnitudes are not directly comparable.

\subsection{Runtime-Synchronous Correctness Monitor}
\label{sec:monitor}

In its second application, $\dstar$ is used as a decision statistic for a correctness monitor. Given a specified operational budget $\varepsilon_{\mathrm{op}}$, the rule
\begin{equation}
\textsc{alarm}(x_{t}) \;\Longleftrightarrow\; \dstar(x_{t})/s \;<\; \varepsilon_{\mathrm{op}}
\label{eq:monitor}
\end{equation}
results in a warning for the current frame $x_{t}$. Crucial for this application is that the score $\dstar(x_{t})$ can be evaluated on the \emph{actually available} image, which may be distorted by the environment, since the evaluation does not depend on an undisturbed reference. Monitoring can therefore take place synchronously with the runtime processing (classification) of the frame. We formulate the rule in this way because its opposite would not imply robustness. Since the calibrated value is determined relative to the radius obtained by the reference attack, and $t^{\mathcal{A}}\ge\rho$ holds, there is no ordering between $\dstar/s$ and the actual radius $\rho$ (cf.\ Remark~\ref{rem:caveat}). A frame for which the monitor does not issue a warning therefore does not necessarily rule out a class flip within $\varepsilon_{\mathrm{op}}$.

The selection of $\varepsilon_{\mathrm{op}}$ with regard to a target correctness risk is a separate problem that cannot be solved using the calibration dataset (see Section~\ref{sec:konform}). Since $\mathcal{D}_{\mathrm{cal}}$ consists of unperturbed, correctly classified inputs, it contains no misclassifications that could be used to estimate a false-negative rate for calibration. Misclassified frames from deployment, however, are perturbed and therefore not exchangeable with $\mathcal{D}_{\mathrm{cal}}$. Controlling a correctness risk in the sense of a distribution-free risk control \citep{angelopoulos2024rcps} therefore requires a labeled calibration sample drawn from the deployment distribution, which is a separate calibration problem. The present evaluation is therefore threshold-free and reports in Section~\ref{sec:res_concurrent} how well the score separates correct from incorrect predictions on corrupted frames.

\subsection{Implementation}
\label{sec:implementierung}

\paragraph{Top-2 computation}
In contrast to Equation~\eqref{eq:dstar}, which computes $\dstar$ as the minimum over all competing classes $c \neq k$, our implementation computes $\dstar$ exclusively based on the top-2 pair. Considering only the second-place class $j$ as competitor to the predicted class $k$, a single backward pass over the scalar $f_k - f_j$ yields the denominator. Our computation of $\dstar$ therefore requires only one forward pass and one backward pass (roughly $2\times$ the forward pass) and is thus suitable for real-time applications. All values given use the top-2 computation.

Calculating the full minimum would require the input gradient of each logit, which can be determined in a bundled backward pass by replicating $x_0$ in $C$ copies and propagating the diagonal of the resulting logit matrix backward. In contrast to the top-2 computation, this requires $C$ forward and $C$ backward computations. Since the top-2 form minimizes over a subset of competitors, it provides an upper bound for the full expression: $\dstar_{\mathrm{full}}(x_0) \le \dstar_{\mathrm{top2}}(x_0)$ pointwise, where $\dstar_{\mathrm{full}}$ and $\dstar_{\mathrm{top2}}$ denote the two forms of \eqref{eq:dstar}. Every violation of the full form is therefore also a violation of the top-2 form. The converse can fail, since a competitor outside the top-2 pair can pull the full minimum below a reference radius that the top-2 value exceeds. The violation rates from Section~\ref{sec:res_conserv} and the calibration factors from Table~\ref{tab:coverage} are therefore upper bounds for those of the full form. The top-2 approximation thus skews the calibration toward a larger safety factor and a higher reported violation rate. Theorem~\ref{satz:coverage} remains unaffected by this.

When measured offline on the conservativity sample (Table~\ref{tab:top2_vs_full}), the difference between the full and Top-2 implementations is small for GTSRB. Here, for the full minimum, $20$ to $31\%$ of the samples are more than $10\%$ below the Top-2 value, and the outlier-robust ratio $s_{99}$ changes by at most $0.04$. For CIFAR-100, with its $100$ classes, the difference is significantly larger: Here, $32$ to $56\%$ of the examples are more than $10\%$ below the Top-2 value, and $s_{99}$ would decrease by a factor of $1.4$ to $2.7$. However, this is the intended trade-off between computational effort and the magnitude of the safety margin in the Top-2 calculation, which, through calibration, compensates for the Top-2 constraint along with the linearisation error.

\paragraph{Reference attacks}
Reference flip distances are obtained in three ways: a directed line search, PGD \citep{madry2018towards}, and Fast Adaptive Boundary (FAB) \citep{croce2020fab}. All three searches use the same window, defined relative to the input norm as $\windowsize = c_{\max}\norm{x_0}_2$ with $c_{\max} = 0.5$, so that the perturbation budget scales with the magnitude of the input. Since the two datasets differ in resolution ($128\times128$ versus $32\times32$), a fixed absolute window would correspond to very different relative budgets.

The directed line search (LS) fixes its direction once at $x_0$ and moves along $\hat{u} = -\nabla m_j(x_0)/\norm{\nabla m_j(x_0)}_{2}$, the steepest-descent direction of the static top-2 margin $m_j(x_0) = f_k(x_0) - f_j(x_0)$. A coarse scan with $\interpolationsteps = 64$ points over $[0,\windowsize]$ locates the first flip, and $\bisectionsteps = 40$ bisection steps between the last unflipped and the first flipped point refine it. A flip is detected via the $\arg\max$ over all classes, so the ray may cross into any competing class.

PGD descends the margin iteratively and is our standard first-order attack for conformal calibration (Section~\ref{sec:konform}). Here, however, we use PGD as a \emph{nearest-$L_2$} search rather than in its usual fixed-budget form, with the update rule
\[
  \delta \leftarrow \Pi_{\windowsize}\!\left(\delta - \PGDStep\,
  \frac{\nabla_\delta \tilde m(x_0+\delta)}{\norm{\nabla_\delta \tilde m(x_0+\delta)}_{2}}\right).
\]
The margin $\tilde m(x_0+\delta) = f_k(x_0+\delta) - \max_{c\neq k} f_c(x_0+\delta)$ is recomputed at every step, so the competing class being targeted can change during the search, whereas the line search direction is fixed by the second-strongest class. Due to the normalization of the gradient, each step has a fixed $L_2$ length of $\PGDStep$, and the projection $\Pi_{\windowsize}$ keeps $\delta$ within the ball of radius $\windowsize$. As soon as the prediction changes, we record $\norm{\delta}_{2}$ as the flip distance of that run. The resulting flip distance is the minimum over $\PGDRestarts = 3$ runs with at most $\PGDSteps = 1000$ steps each and $\PGDStep = 0.01$. The first run starts at $\delta = 0$, the others at random points within $\windowsize$.

FAB instead targets the shortest perturbation directly and typically yields the tightest of the three references. In each iteration, FAB linearizes the decision boundaries around the current search point and moves it toward the hyperplane of the nearest class, with each step additionally weighted toward $x_0$ to keep the perturbation small. Starting from $x_0$, the linearised distance to the second-strongest class is exactly \eqref{eq:dstar}. Since FAB takes the minimum over all candidate classes, it starts from a distance of at most $\dstar$ and then corrects the linearisation iteratively. We use $\FABSteps = 100$ iterations and $\FABRestarts = 3$ runs with the standard parameters $\alpha_{\max} = 0.1$, $\beta = 0.9$, and $\eta = 1.05$ and the final search enabled (notation of the original paper; not to be confused with the $\alpha$ and $\beta$ used in this paper). We disable the projection onto $[0,1]^d$ so that all three references operate in the same unconstrained space in which \eqref{eq:dstar} is linearised. For computational efficiency, FAB considers only the nine competing classes with the highest logits per iteration instead of all $C-1$. Boundaries of classes outside this set cannot be targeted, so the measured distance may overestimate the minimal one.

Censoring is determined per reference: a sample is right-censored if the respective search finds no flip with $\norm{\delta}_2 \le \windowsize$. Censored samples are excluded from calibration and evaluation. The safety factor $s_{\mathrm{cal}}$ \eqref{eq:s} is calibrated on $\mathcal{D}_{\mathrm{cal}}$ and evaluated on the disjoint set $\mathcal{D}_{\mathrm{test}}$. The split and all random initializations use fixed seeds.

\section{Experiments}
\label{sec:experiments}

We evaluate five models on GTSRB ($C = 43$, $128 \times 128$) and CIFAR-100 ($C = 100$, $32 \times 32$). GTSRB is our primary application setting. CIFAR-100 serves as a harder stress test, since the models reach a lower clean accuracy there. Four of the models are encoder variants with latent dimension $d_z = 1024$: a $\beta$-VAE \citep{higgins2017beta}, a Swin-VAE \citep{liu2021swin}, a deterministic autoencoder and a contractive VAE \citep{rifai2011contractive}. On CIFAR-100 the three convolutional variants use a deeper encoder than on GTSRB, since the shallower one reaches lower accuracy on this dataset. Despite their names, all four are trained as classifiers, i.e.\ an encoder followed by a classification head, and differ in the regularisation of the latent space. Because the autoencoder-based models reach only modest accuracy on CIFAR-100, the fifth model is a WRN-28-10 \citep{Zagoruyko2016WideRN}, a standard classifier with competitive accuracy that serves as a reference. On GTSRB we additionally train a deliberately under-converged WRN-28-10 for $2$ epochs, against $100$ epochs for the converged checkpoint. This control separates the effect of decision-boundary quality from the effect of the architecture at the same backbone. We call all other models converged. Since the control classifies only few samples correctly, we report it separately and exclude it from all averages.

We evaluate $\dstar$ along five questions, numbered in the order in which Section~\ref{sec:results} discusses them. Table~\ref{tab:protocols} assigns each question to a protocol.
\begin{itemize}
  \evalitem{E1}\label{evq:calibration} \textbf{Calibration.} How often does $\dstar$ exceed the
  flip distance found by a reference attack (conservativity check), how large
  is the resulting factor $s$, and does it reach its target coverage on a
  held-out split?
  \evalitem{E2}\label{evq:runtime} \textbf{Runtime.} Does a single evaluation of $\dstar$ fit
  into the $33$\,ms budget of a $30$\,FPS perception cycle?
  \evalitem{E3}\label{evq:prediction} \textbf{Prediction.} Does $\dstar$ on the clean frame order
  the severity at which that sample later fails?
  \evalitem{E4}\label{evq:tracking} \textbf{Tracking.} Does $\dstar$ on a degraded frame
  separate correct from incorrect predictions, and does its mean follow
  accuracy as severity increases?
  \evalitem{E5}\label{evq:denominator} \textbf{Denominator.} Does the margin-gradient denominator
  of \eqref{eq:dstar} improve on the raw margin $\gamma$ and the single-logit
  surrogate $\dstarnull$ in the measurements of E1, E3 and E4?
\end{itemize}
E3 and E4 require corrupted images in addition to the clean data. Following \citet{hendrycks2019benchmarking}, we use nine of their corruption types with direct physical analogues in sensor and environmental degradation (Tables~\ref{tab:corruption_def} and~\ref{tab:corruption}). We exclude the purely digital artifacts (e.g.\ JPEG compression, pixelation, elastic transform) they propose as they do not correspond to a physical degradation process. Each perturbation $T_{\cidx,\sev}(x_i)$ is applied at a fixed, level-specific RNG seed for reproducibility. Formally, the corruption set is $\mathcal{T}=\{T_{\cidx,\sev}\mid \cidx\in\{1,\dots,9\},\,\sev\in\{1,\dots,\sevlevels\}\}$ with $T_{\cidx,\sev}\colon\mathcal{X}\to\mathcal{X}$. 

\begin{table*}[th]
\centering
\caption{Evaluation questions (E1-E5) and protocols.}
\label{tab:protocols}
\scriptsize
\setlength{\tabcolsep}{4pt}
\begin{tabular}{L{0.6cm} L{2.3cm} L{1.9cm} L{2.6cm} L{3.0cm} L{2.6cm} L{1.5cm}}
\toprule
 & Protocol & $\dstar$ evaluated on & Target & Metric & Compared against & Results \\
\midrule
E1 & Conservativity check, calibration & clean input & flip distance $t^{\mathcal{A}}$ (LS, PGD, FAB) & violation rate at $s{=}1$, $s_{\mathrm{req}}$, $s_{\mathrm{cal}}$, test coverage & --- & \S\ref{sec:res_conserv} \\
E2 & Latency & test frame & --- & ms per frame & --- & \S\ref{sec:res_conserv} \\
E3 & Predictive & clean input & critical severity $\sev^{*}_{\cidx}(x_i)$ \eqref{eq:critsev} & Spearman corr. & MSP, entropy, energy, ODIN, DOCTOR, recon.\ error & \S\ref{sec:res_predictive} \\
E4 & Concurrent & degraded frame $T_{\cidx,\sev}(x_i)$ & correctness $c_i^{(\cidx,\sev)}$ & AUROC; Spearman across severity levels & MSP, entropy, energy, ODIN, DOCTOR, recon.\ error (AUROC only) & \S\ref{sec:res_concurrent} \\
E5 & Denominator ablation & as E1, E3, E4 & as E1, E3, E4 & as E1, E3, E4 & $\gamma$, $\dstarnull$ & \S\ref{sec:res_ablation} \\
\bottomrule
\end{tabular}
\par\smallskip
\raggedright\footnotesize E5 repeats the protocols of E1, E3 and E4 with $\gamma$ and $\dstarnull$.
\end{table*}

\begin{table}[hb]
    \centering
    \caption{Corruption types and levels.}
    \label{tab:corruption_def}
    \scriptsize
    \setlength{\tabcolsep}{4pt}
    \begin{tabular}{L{2.2cm} L{4.6cm} C{1.2cm}}
    \toprule
         Category & Corruptions & Levels $\sevlevels$ \\
         \midrule
Sensor-level & salt-and-pepper, Gaussian, shot noise & 8 \\
Weather/ scene & fog, motion blur, snow, spatter, frost, brightness & 5 \\
\bottomrule
    \end{tabular}
\end{table}

\begin{table}[htbp]
\centering
\caption{Parametrisation of the three sensor-near corruption types over eight monotonically increasing severity levels. Shot noise is parameterised inversely (a smaller value denotes stronger noise).}
\label{tab:corruption}
\scriptsize
\setlength{\tabcolsep}{4pt}
\begin{tabular}{lcccccccc}
\toprule
Type & 1 & 2 & 3 & 4 & 5 & 6 & 7 & 8 \\
\midrule
Salt-and-Pepper ($p$)        & 0.02 & 0.06 & 0.12 & 0.20 & 0.30 & 0.45 & 0.60 & 0.80 \\
Gaussian ($\sigma$)          & 0.05 & 0.10 & 0.15 & 0.25 & 0.40 & 0.60 & 0.85 & 1.20 \\
Shot ($\lambda$, inverse)    & 200  & 100  & 50   & 25   & 10   & 5    & 3    & 1 \\
\bottomrule
\end{tabular}
\end{table}

The predictive and concurrent protocols run on the full test set of each dataset, restricted per model to the samples $\mathcal{S}$ that the model classifies correctly on the clean frame. The conservativity check and the conformal calibration are more expensive per sample. They run on a fixed draw of $600$ clean samples per dataset, again restricted to the correctly classified samples. Both datasets go through the same calibration procedure (Section~\ref{sec:konform}).

We compare $\dstar$ against six label-free baselines: MSP \citep{hendrycks2017baseline}, predictive entropy, energy \citep{liu2020energy}, ODIN \citep{liang2018enhancing}, DOCTOR \citep{granese2021doctor}, and reconstruction error. For the reconstruction error baseline, a decoder is fitted after the training of the classifiers on the frozen encoder of all models. The decoder is not used for the classification or for $\dstar$. We call the first five \emph{logit-based}, since each is a function of the logits at the current frame alone. Reconstruction error is a density-style signal of a different kind, since it estimates the distance of the input from the learned data manifold.
DOCTOR represents label-free failure prediction without additional training. We focus on baseline methods, that rely exclusively on the trained network. Comparing against methods that require an auxiliary network, such as ConfidNet \citep{corbiere2021confidnet} or Activation Anomaly Analysis \citep{Sperl_2021}, is left to future work. We also do not compare against out-of-distribution detectors such as ViM \citep{Wang2022}, ReAct \citep{Sun2021} or the Mahalanobis detector \citep{lee2018simple}, since they score the atypicality of an input with respect to the training distribution, which is a different question (Section~\ref{sec:relatedwork}).

\subsection{Calibration and Runtime}
\label{sec:exp_conserv}

Since the first-order approximation carries no formal conservativity guarantee, we test how often $\dstar$ exceeds the flip distance found by a reference attack. Of the $600$ clean samples drawn per dataset, we retain those the model classifies correctly; Table~\ref{tab:conserv} reports the resulting count $n$ per model. For each retained sample we obtain the three reference flip distances of Section~\ref{sec:implementierung} and count a violation when $\dstar(x_i) > t^{\mathcal{A}}(x_i)$.
The uncensored samples are partitioned disjointly into $\mathcal{D}_{\mathrm{cal}}$ and $\mathcal{D}_{\mathrm{test}}$ by a fixed random assignment drawn independently of the data, so the two parts are of approximately equal size; the safety factor $s$ is fixed via the conformal quantile \eqref{eq:s} on $\mathcal{D}_{\mathrm{cal}}$ and the residual violation rate reported on $\mathcal{D}_{\mathrm{test}}$, whose size is given in Table~\ref{tab:coverage}.

Latency is measured on a single NVIDIA RTX A6000 (CUDA 12.1, cuDNN 8.9.2, PyTorch 2.2.0) at batch size $1$, with FP32 weights and activations and PyTorch's default TF32 setting, under which convolutions run in TF32 and linear layers in full FP32. After $6$ discarded warm-up passes, each of $200$ distinct test images is timed once, with 
\texttt{torch.cuda.synchronize()} before starting and before stopping the timer. The reported time covers the complete computation of $\dstar$, i.e.\ the forward pass through encoder and head, the backward pass of $f_k-f_j$ to the input, the norm and the division, and excludes the host-to-device transfer. It therefore includes the classification itself and upper-bounds the additional cost of the monitor.

\subsection{Predictive protocol}
\label{sec:exp_predictive}

For each sample $x_i\in\mathcal{S}$ and each corruption type $q$, the \emph{predictive} protocol correlates the score $\dstar(x_i)$ (calculated on the clean image) with the critical severity $\sev^*_q(x_i)$. The critical severity is the lowest severity level at which the top-1 prediction deviates from the label of the clean image:
\begin{equation}
\sev^{*}_{\cidx}(x_i)=\min\big\{\sev\in\{1,\dots,\sevlevels\}\;\big|\;\hat{y}_i^{(\cidx,\sev)}\neq y_i\big\}.
\label{eq:critsev}
\end{equation}

If a sample is correctly classified up to the highest level $\sevlevels$, it is right-censored; that is, its critical severity is unknown and lies above $\sevlevels$. As metric, we use the Spearman rank correlation $\spearman$, separated by corruption type and calculated over the set $\mathcal{S}_q\subseteq\mathcal{S}$ of uncensored samples. A positive correlation means that samples with a larger estimated boundary distance tend to be misclassified only at higher severity levels. Since $\dstar$ is determined only from the clean image and $\sev^*_q$ is determined only from the predictions on the corrupted images, the two quantities do not share any input. Therefore, the association is predictive. We calculate the same correlation for all baseline methods whose scores are also evaluated on the clean image.

Limiting the analysis to uncensored samples excludes precisely the most robust samples. We therefore report for each corruption type the number of uncensored samples on which the correlation is based (column $\bar n$). Combined with the total number of correctly classified samples, this yields the censored proportion. To check whether this exclusion distorts the results, we also calculate the Spearman correlation between $\dstar$ and $\sev^*_q$ across all samples in $\mathcal{S}$ (column $\dstar_{\mathrm{all}}$). To do this, the censored samples need a critical severity level, so we assign them $\sevlevels+1$. This means they rank above all uncensored samples, since they remain correctly classified up to the highest level, and are tied with one another, since their order cannot be determined.

Since the type of corruption in deployment is unknown, $\dstar$ would need to indicate, across all types, how early a sample fails. For the \emph{Aggregated} row, we therefore pool the pairs $(\dstar(x_i), \sev^*_q(x_i))$ for all nine types and calculate the Spearman correlation across the entire pool,
\begin{equation}
\spearman^{\mathrm{agg}}=\mathrm{Spearman}\Big(\bigcup_{\cidx=1}^{9}\big\{\big(\dstar(x_i),\,\sev^{*}_{\cidx}(x_i)\big) : x_i\in\mathcal{S}_{\cidx}\big\}\Big),
\label{eq:agg_pred}
\end{equation}
and similarly for $\dstar_{\mathrm{all}}$ over $\mathcal{S}$ and for the baselines. Each sample is represented up to nine times in the pool, always with the same $\dstar(x_i)$, but with critical severities of different types. Since the severity levels of the types are not aligned with one another, differences between the types are also factored into the value, and it is not directly comparable to the values of the individual types. We therefore base our conclusions about individual corruption families on the per-type rows.

\subsection{Concurrent protocol}
\label{sec:exp_concurrent}

During deployment, $\dstar$ is computed on the current frame, which may be corrupted by environmental factors. The \emph{concurrent} protocol simulates this situation and computes $\dstar$ on the corrupted frame $T_{q,v}(x_i)$. As in the predictive protocol, the clean image serves only to restrict the evaluation to samples that are correctly classified without corruption. For each corrupted frame, we record whether the prediction is still correct, i.e., $c_i^{(q,v)}=\mathbf{1}[\hat y_i^{(q,v)}=y_i]$. We consider two aspects. First, whether $\dstar$ separates correct from incorrect predictions on individual frames. An alarm rule based on \eqref{eq:monitor} would trigger for small values of $\dstar$ and would be useful as a correctness monitor only if incorrectly classified frames actually received smaller values than correctly classified ones. For each corruption type, we therefore compute the AUROC of $\dstar$ with respect to $c_i^{(q,v)}$ over the frames of all severity levels (column $\bar n$), and likewise for each baseline.
Second, whether $\dstar$ decreases together with accuracy as corruption increases, i.e., whether the score reflects the progressive deterioration. To this end, we compute the mean $\dstar$ and the accuracy at each level and the Spearman correlation between the two across the five or eight levels of the respective type.

The AUROC per type evaluates the separation within a given corruption type. An alarm rule in deployment, on the other hand, would examine frames of all types and severity levels and use a single threshold. For the \emph{Aggregated} row, we therefore calculate the AUROC across the frames of all nine types and severity levels combined,
\begin{equation}
\mathrm{AUROC}^{\mathrm{agg}}=\mathrm{AUROC}\Big(\bigcup_{\cidx=1}^{9}\big\{\big(\dstar(T_{\cidx,\sev}(x_i)),\,c_i^{(\cidx,\sev)}\big) : x_i\in\mathcal{S},\ \sev=1,\dots,\sevlevels\big\}\Big).
\label{eq:agg_conc}
\end{equation}
Types with eight levels are included with more frames than those with five. As with the predictive protocol, we base statements about individual corruption families on the per-type rows.

\section{Results}
\label{sec:results}
\subsection{Calibration and Runtime}
\label{sec:res_conserv}

Uncalibrated ($s=1$), $\dstar$ overestimates the flip distance found by PGD and FAB on most samples (Table~\ref{tab:conserv}). Against PGD, the violation rate is $0.65$ to $0.75$ on GTSRB and $0.78$ to $0.89$ on CIFAR-100. On each model, the rate is lowest against the line search and highest against FAB.

Calibration against PGD brings the violation rate close to the target level. At $1-\alpha=0.95$, $s_{\mathrm{cal}}$ lies between $1.52$ and $1.65$ on GTSRB, and the test coverage between $0.94$ and $0.97$ (Table~\ref{tab:coverage}). This means that $3$ to $6$ percent of the test samples remain violations against PGD, compared with $65$ to $75$ percent uncalibrated. The autoencoder-based encoders and the WRN-28-10 lie in the same range, so the factor is stable across architecture families on this dataset. CIFAR-100 requires considerably larger factors, from $5.29$ for the C-VAE to $24.26$ for the WRN-28-10. On both datasets and for the three values of $\alpha$, the empirical coverage lies within about $2\sigma$ of the target, with $\sigma$ including the variability of the calibration draw.

\begin{figure}[h!]
\centering
\includegraphics[width=0.9\columnwidth]{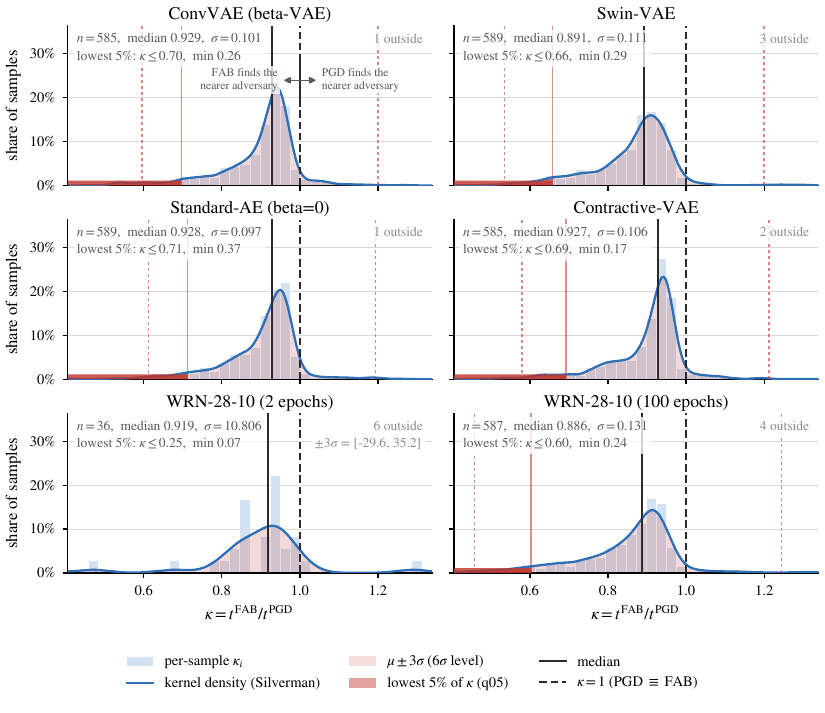}
\caption{Per-sample ratio $\kappa_i = t^{\mathrm{FAB}}(x_i)/t^{\mathrm{PGD}}(x_i)$ per architecture on GTSRB, so that values below one mean FAB finds the nearer adversary.}
\label{fig:distribution_plot_gtsr}
\end{figure}

\begin{figure}[h!]
\centering
\includegraphics[width=0.9\columnwidth]{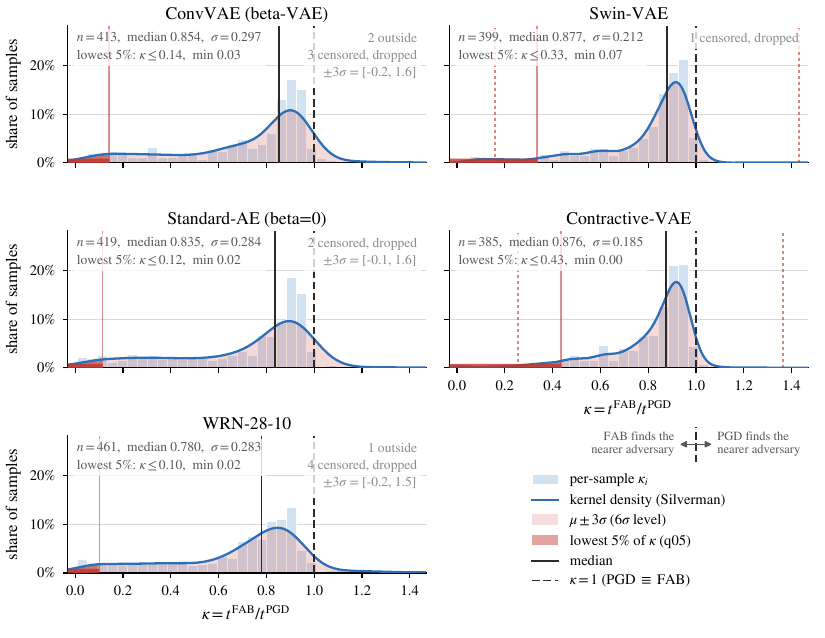}
\caption{As Figure~\ref{fig:distribution_plot_gtsr}, on CIFAR-100.} 
\label{fig:distribution_plot}
\end{figure}

A factor calibrated against PGD is less conservative relative to the sharper FAB reference. Figures~\ref{fig:distribution_plot_gtsr}and~\ref{fig:distribution_plot} show the per-sample ratio $\kappa$ between the two. In the median, FAB finds the boundary $7$ to $11$ percent closer than PGD on GTSRB and $12$ to $22$ percent closer on CIFAR-100. Both distributions have a long lower tail, which is much heavier on CIFAR-100, where FAB finds the boundary for some samples more than ten times closer. The dependence of $s_{\mathrm{cal}}$ on the reference is therefore considerably larger on CIFAR-100.

On GTSRB, the subpopulation covered by Theorem~\ref{satz:coverage} is nearly the full sample, since the correctness filter removes fewer than $3$ percent of the inputs and PGD censors none. On CIFAR-100, the correctness filter removes $23$ to $36$ percent of the inputs, while PGD censoring stays below $1$ percent.

One evaluation of $\dstar$ takes at most $15.22$\,ms on average, for the Swin-VAE on GTSRB, which is well within the $33$\,ms budget of a $30$\,FPS cycle. The convolutional encoders need $2$ to $4$\,ms. Even for the Swin-VAE on GTSRB, $95\%$ of the frames are processed within $17.4$\,ms.

\begin{table*}[t]
\centering

\caption{Conservativity check. $n$ is the number of correctly classified clean samples out of $600$ drawn per dataset. $s_{\mathrm{req}}=\max_i\hat t(x_i)/t^{\mathrm{LS}}(x_i)$ is reported for $\hat t\in\{\dstarnull,\dstar\}$; as a maximum against the LS reference, it is not comparable with $s_{\mathrm{cal}}$ (Table~\ref{tab:coverage}). Viol.\ is the violation rate at $s=1$ against the LS, PGD and FAB references, each over the samples uncensored under that reference. Cens.\ is the share of samples for which the line search finds no flip within the
window; PGD and FAB censoring affects at most four samples per model and is omitted. Lat.\ is the mean latency of one evaluation of $\dstar$ including the classifier forward pass (Section~\ref{sec:exp_conserv}).}
\label{tab:conserv}
\footnotesize
\setlength{\tabcolsep}{3pt}
\begin{tabular}{lcccccccc cccccccc}
\toprule
 & \multicolumn{8}{c}{GTSRB} & \multicolumn{8}{c}{CIFAR-100} \\
\cmidrule(lr){2-9} \cmidrule(lr){10-17}
 & & \multicolumn{2}{c}{$s_{\mathrm{req}}$} & \multicolumn{3}{c}{Viol.\ @ $s{=}1$} & Cens. & Lat. & & \multicolumn{2}{c}{$s_{\mathrm{req}}$} & \multicolumn{3}{c}{Viol.\ @ $s{=}1$} & Cens. & Lat. \\
\cmidrule(lr){3-4} \cmidrule(lr){5-7} \cmidrule(lr){11-12} \cmidrule(lr){13-15}
Model & $n$ & $\dstarnull$ & $\dstar$ & LS & PGD & FAB & LS & (ms) & $n$ & $\dstarnull$ & $\dstar$ & LS & PGD & FAB & LS & (ms) \\
\midrule
$\beta$-VAE            & 585 & 2.23 & 1.65 & 0.25 & 0.72 & 0.90 & 0.000 & 2.00  & 416 & 124.15 & 31.13 & 0.85 & 0.88 & 0.96 & 0.002 & 3.51 \\
Swin-VAE               & 589 & 2.76 & 2.56 & 0.55 & 0.69 & 0.91 & 0.000 & 15.22 & 400 & $\infty^{\S}$ & $\infty^{\S}$ & 0.80 & 0.83 & 0.95 & 0.005 & 14.74 \\
AE ($\beta{=}0$)       & 589 & 2.91 & 1.79 & 0.35 & 0.75 & 0.88 & 0.000 & 1.99  & 421 &  86.38 & 25.19 & 0.85 & 0.87 & 0.96 & 0.010 & 2.58 \\
C-VAE                  & 585 & 2.77 & 1.52 & 0.29 & 0.74 & 0.91 & 0.000 & 1.97  & 385 &  41.27 &  9.96 & 0.77 & 0.78 & 0.90 & 0.000 & 3.57 \\
WRN-28-10$^{\dagger}$  &  36 & 3.16 & 2.78 & 0.06 & 0.17 & 0.39 & 0.111 & 7.43$^{\ddagger}$ & \no & \no & \no & \no  & \no  & \no  & \no   & \no   \\
WRN-28-10              & 587 & 2.35 & 1.62 & 0.17 & 0.65 & 0.86 & 0.003 & 7.43  & 465 & 201.16 & 39.86 & 0.79 & 0.89 & 0.97 & 0.004 & 11.83 \\
\bottomrule
\end{tabular}
\par\smallskip
\raggedright\footnotesize
$^{\dagger}$Under-converged GTSRB control (Section~\ref{sec:experiments}), which exists only on GTSRB. LS-based figures rest on $32$, PGD- and FAB-based figures on $36$ samples; indicative only.\\
$^{\ddagger}$Not measured separately; we report the latency of the converged checkpoint, which has the same backbone and input size.\\
$^{\S}$One sample lies numerically on the decision boundary ($t^{\mathrm{LS}}=0$ at $\dstar\approx5\cdot10^{-5}$), so the maximum diverges. Excluding samples with $t^{\mathrm{LS}}<10^{-3}$ gives $s_{\mathrm{req}}=36.71$ ($\dstarnull$) and $8.29$ ($\dstar$); the other columns are unaffected.
\end{table*}

\begin{table*}[t]
\centering

\caption{Split-conformal coverage of $\dstar/s$ against the PGD reference. $s_{\mathrm{cal}}$ is the quantile \eqref{eq:s} on the calibration split, cov the empirical coverage on the disjoint test split of size $n$. The $\pm$ values give $\sigma=\sqrt{\alpha(1-\alpha)/n}$ at the target $1-\alpha$. This $\sigma$ covers the test split only; including the variability of the calibration draw enlarges it by about $\sqrt{2}$.}
\label{tab:coverage}
\scriptsize
\setlength{\tabcolsep}{2.0pt}
\begin{tabular}{l r rl rl rl r rl rl rl}
\toprule
 & \multicolumn{7}{c}{GTSRB} & \multicolumn{7}{c}{CIFAR-100} \\
\cmidrule(lr){2-8}\cmidrule(lr){9-15}
 & & \multicolumn{2}{c}{$\alpha{=}0.05$} & \multicolumn{2}{c}{$\alpha{=}0.10$} & \multicolumn{2}{c}{$\alpha{=}0.20$} & & \multicolumn{2}{c}{$\alpha{=}0.05$} & \multicolumn{2}{c}{$\alpha{=}0.10$} & \multicolumn{2}{c}{$\alpha{=}0.20$} \\
\cmidrule(lr){3-4}\cmidrule(lr){5-6}\cmidrule(lr){7-8}\cmidrule(lr){10-11}\cmidrule(lr){12-13}\cmidrule(lr){14-15}
Model & $n$ & $s_{\mathrm{cal}}$ & cov & $s_{\mathrm{cal}}$ & cov & $s_{\mathrm{cal}}$ & cov & $n$ & $s_{\mathrm{cal}}$ & cov & $s_{\mathrm{cal}}$ & cov & $s_{\mathrm{cal}}$ & cov \\
\midrule
$\beta$-VAE      & 316 & 1.52 & .95{\scriptsize$\pm$.01} & 1.39 & .89{\scriptsize$\pm$.02} & 1.29 & .75{\scriptsize$\pm$.02}& 212 & 12.90 & .94{\scriptsize$\pm$.02} & 10.28 & .90{\scriptsize$\pm$.02} & 7.98  & .84{\scriptsize$\pm$.03} \\
Swin-VAE         & 318 & 1.53 & .94{\scriptsize$\pm$.01} & 1.44 & .87{\scriptsize$\pm$.02} & 1.32 & .76{\scriptsize$\pm$.02} & 202 & 5.92  & .93{\scriptsize$\pm$.02} & 4.39  & .84{\scriptsize$\pm$.02} & 3.04  & .77{\scriptsize$\pm$.03} \\
AE ($\beta{=}0$) & 316 & 1.59 & .94{\scriptsize$\pm$.01} & 1.50 & .90{\scriptsize$\pm$.02} & 1.39 & .79{\scriptsize$\pm$.02} & 215 & 12.55 & .97{\scriptsize$\pm$.01} & 9.44  & .91{\scriptsize$\pm$.02} & 6.69  & .73{\scriptsize$\pm$.03} \\
C-VAE            & 316 & 1.52 & .94{\scriptsize$\pm$.01} & 1.43 & .89{\scriptsize$\pm$.02} & 1.34 & .82{\scriptsize$\pm$.02} & 196 & 5.29  & .96{\scriptsize$\pm$.02} & 4.18  & .92{\scriptsize$\pm$.02} & 3.10  & .82{\scriptsize$\pm$.03} \\
\midrule
WRN-28-10              & 315 & 1.65 & .97{\scriptsize$\pm$.01} & 1.48 & .90{\scriptsize$\pm$.02} & 1.35 & .78{\scriptsize$\pm$.02} & 228 & 24.26 & .96{\scriptsize$\pm$.01} & 17.70 & .92{\scriptsize$\pm$.02} & 12.52 & .82{\scriptsize$\pm$.03} \\
WRN-28-10$^{\dagger}$  & 16  & 2.79$^{\ddagger}$ & 1.00{\scriptsize$\pm$.05}$^{\ddagger}$ & 2.40$^{\ddagger}$ & 1.00{\scriptsize$\pm$.08}$^{\ddagger}$ & 1.07 & .94{\scriptsize$\pm$.10} & \no & \no & \no & \no & \no & \no & \no \\
\bottomrule
\end{tabular}

\par\smallskip
\raggedright\footnotesize
$^{\dagger}$Under-converged GTSRB control ($n_{\mathrm{cal}}=20$). The row above shows the converged GTSRB checkpoint and, for CIFAR-100, the separate CIFAR-100 WRN-28-10.\\
$^{\ddagger}$Saturated quantile: $s_{\mathrm{cal}}$ equals the sample maximum, so $\mathrm{cov}=1$ holds by construction.
\end{table*}

\subsection{Predictive Protocol}
\label{sec:res_predictive}
On the clean frame, $\dstar$ correlates positively with the critical severity for each corruption type and model on both datasets (Table~\ref{tab:predictive_baselines}; per-model values in Tables~\ref{tab:predictive_bvae}--\ref{tab:predictive_wrn}). Per type, the correlation lies between $0.37$ and $0.63$ on GTSRB and between $0.31$ and $0.51$ on CIFAR-100. It is highest for salt-and-pepper and Gaussian noise on GTSRB and for spatter and brightness on CIFAR-100, and fog is the weakest type on four of the five CIFAR-100 models, all except the WRN-28-10.

On CIFAR-100, $\dstar$ is the strongest predictor on every corruption type, ahead of the best label-free baseline by $0.17$ to $0.29$. Per model, it leads on $44$ of the $45$ model--corruption pairs; the exception is brightness on the C-VAE. On the WRN-28-10, the most accurate CIFAR-100 model, the lead is $0.18$ to $0.37$ per type (Table~\ref{tab:predictive_wrn}). There, MSP and entropy are even slightly anti-correlated with the critical severity on salt-and-pepper.

On GTSRB, $\dstar$ and the logit-based baselines are on par. In the aggregate, $\dstar$ lies marginally above entropy. Per type, $\dstar$ leads on salt-and-pepper, Gaussian noise, motion blur and spatter, is level with the best baseline on shot noise and brightness, and trails it by at most $0.03$ on fog, snow and frost. Reconstruction error correlates only weakly or negatively throughout.

These results do not depend on excluding the censored samples. Censoring removes about half of the samples on GTSRB and about $12\%$ on CIFAR-100, with large differences between types. On GTSRB, for example, fog flips $90\%$ of the samples within the severity range, spatter only $14\%$. Including the censored samples (column $\dstar_{\mathrm{all}}$) raises the aggregate on both datasets. The only clear drop occurs for brightness on GTSRB, where $82\%$ of the samples never flip and therefore share one tied rank.

\begin{table}[htbp]
\centering

\caption{Predictive protocol (Section~\ref{sec:exp_predictive}): Spearman correlation between each clean-frame score and the critical severity, computed per model and averaged over the five models per dataset. Entr: predictive entropy, Enrg: energy, Doct: DOCTOR, Rec: reconstruction error. $\bar n$: uncensored samples per row; $\dstar_{\mathrm{all}}$: correlation including the censored samples; Aggregated: per model pooled over all nine types~\eqref{eq:agg_pred}, then averaged. Bold: best per row and dataset, excluding $\dstar_{\mathrm{all}}$. The under-converged GTSRB control is reported in Table~\ref{tab:predictive_wrn_ctrl}.}
\label{tab:predictive_baselines}
\scriptsize
\setlength{\tabcolsep}{2.2pt}
\begin{tabular}{l r cccccccc r cccccccc}
\toprule
 & \multicolumn{9}{c}{GTSRB} & \multicolumn{9}{c}{CIFAR-100} \\
\cmidrule(lr){2-10}\cmidrule(lr){11-19}
Corruption & $n$ & $\dstar$ & MSP & Entr & Enrg & ODIN & Doct & Rec & $\dstar_{\mathrm{all}}$ & $n$ & $\dstar$ & MSP & Entr & Enrg & ODIN & Doct & Rec & $\dstar_{\mathrm{all}}$ \\
\midrule
Salt-and-Pepper & 3223 & \textbf{0.63} & 0.58 & 0.62 & 0.61 & 0.58 & 0.58 & $-$0.30 & 0.62 & 4127 & \textbf{0.38} & 0.10 & 0.08 & 0.06 & $-$0.09 & 0.10 & $-$0.18 & 0.38 \\
Gaussian        & 2740 & \textbf{0.58} & 0.53 & 0.56 & 0.54 & 0.51 & 0.53 & $-$0.26 & 0.63 & 4126 & \textbf{0.40} & 0.11 & 0.09 & 0.07 & $-$0.10 & 0.11 & $-$0.19 & 0.40 \\
Shot            & 1115 & \textbf{0.50} & 0.49 & \textbf{0.50} & 0.40 & 0.37 & 0.49 & 0.00 & 0.49 & 4114 & \textbf{0.40} & 0.11 & 0.10 & 0.09 & $-$0.09 & 0.11 & $-$0.17 & 0.40 \\
Fog             & 3461 & 0.39 & 0.36 & 0.40 & \textbf{0.41} & 0.39 & 0.36 & $-$0.22 & 0.47 & 4109 & \textbf{0.31} & 0.06 & 0.04 & 0.03 & $-$0.12 & 0.06 & $-$0.11 & 0.32 \\
Motion-Blur     & 975 & \textbf{0.37} & 0.35 & 0.36 & 0.29 & 0.28 & 0.35 & 0.02 & 0.37 & 3865 & \textbf{0.34} & 0.09 & 0.07 & 0.05 & $-$0.13 & 0.09 & 0.05 & 0.34 \\
Snow            & 1686 & 0.49 & 0.50 & \textbf{0.51} & 0.48 & 0.45 & 0.50 & $-$0.21 & 0.56 & 3672 & \textbf{0.41} & 0.15 & 0.14 & 0.19 & $-$0.06 & 0.15 & $-$0.10 & 0.44 \\
Spatter         & 521 & \textbf{0.42} & 0.36 & 0.36 & 0.37 & 0.31 & 0.36 & $-$0.42 & 0.45 & 2658 & \textbf{0.51} & 0.30 & 0.28 & 0.30 & 0.01 & 0.30 & $-$0.10 & 0.52 \\
Frost           & 1803 & 0.42 & 0.43 & \textbf{0.44} & 0.43 & 0.42 & 0.43 & $-$0.12 & 0.54 & 3605 & \textbf{0.41} & 0.16 & 0.14 & 0.16 & $-$0.08 & 0.16 & $-$0.05 & 0.45 \\
Brightness      & 709 & \textbf{0.46} & \textbf{0.46} & \textbf{0.46} & 0.42 & 0.40 & \textbf{0.46} & $-$0.06 & 0.36 & 2355 & \textbf{0.47} & 0.29 & 0.27 & 0.30 & 0.02 & 0.29 & 0.04 & 0.45 \\
\midrule
Aggregated      & 16232 & \textbf{0.29} & 0.27 & 0.28 & 0.27 & 0.26 & 0.27 & $-$0.11 & 0.33 & 32631 & \textbf{0.32} & 0.13 & 0.11 & 0.11 & $-$0.05 & 0.12 & $-$0.08 & 0.35 \\
\bottomrule
\end{tabular}
\end{table}

\subsection{Concurrent Protocol}
\label{sec:res_concurrent}

\paragraph{Per-frame separation.}
On GTSRB, $\dstar$ separates correct from incorrect predictions on the degraded frame with a pooled AUROC of $0.898$ (Table~\ref{tab:concurrent_averaged_with_rec}). It is lowest on fog, which is also the weakest type for the logit-based scores. The four encoders differ little, with aggregates between $0.897$ and $0.910$ (Appendix~\ref{app:tables}).

Predictive entropy separates slightly better than $\dstar$ on every GTSRB corruption type, by $0.7$ to $3.0$ AUROC points per type and $2.1$ points in the aggregate. In the aggregate, MSP, DOCTOR and energy are also slightly ahead of $\dstar$, and ODIN is level with it. Reconstruction error is competitive only under sensor-near noise and falls below chance on fog, motion blur and frost.

On CIFAR-100, the separation is weaker, with an aggregate AUROC of $0.675$ and individual models between $0.571$ and $0.746$, and it depends on the corruption family. Under sensor-near noise, $\dstar$ falls below chance on the C-VAE for salt-and-pepper and Gaussian noise and on the WRN-28-10 for salt-and-pepper (Appendix~\ref{app:tables}). This means that on these frames, $\dstar$ tends to assign larger values to misclassified frames than to correctly classified ones. For each of the five models, the best logit-based score separates better on these three types, and reconstruction error is the strongest score there.

On the six structured and weather corruptions, $\dstar$ is on average the strongest label-free score, ahead of the best baseline by $0.01$ to $0.04$. It leads on all six types for the WRN-28-10, the AE and the $\beta$-VAE, and on five of six for the Swin-VAE, where the best logit-based score is ahead on snow. On the C-VAE it leads on none of the six types. As on GTSRB, reconstruction error falls below chance on fog, motion blur and frost. In the aggregate, which pools both families, $\dstar$ lies slightly below MSP, entropy and DOCTOR, clearly below energy, and above ODIN and reconstruction error.

\paragraph{Tracking across severity levels.}
On GTSRB, the per-level Spearman correlation between the mean $\dstar$ and accuracy is about $1.0$ for most corruption types and models. On CIFAR-100, snow, spatter, frost and brightness reach $1.0$ on each of the five models (Table~\ref{tab:spearman_perlevel}). Motion blur also tracks positively but more weakly, with its lowest value on the WRN-28-10 ($0.70$). Fog tracks positively on four models and is slightly negative on the C-VAE ($-0.10$). 
Under sensor-near noise, the behaviour on CIFAR-100 differs between models. On salt-and-pepper, the correlation is negative on all five models, from $-0.17$ to $-0.95$. On Gaussian and shot noise, it is negative on the C-VAE and the WRN-28-10 and positive on the other three, where it reaches $0.79$ only on the AE. A negative value means that the mean $\dstar$ rises while accuracy falls, so heavily degraded frames receive larger values than moderately degraded ones. We call this effect a rebound. It is most pronounced on the C-VAE and the WRN-28-10, the same two models on which $\dstar$ falls below chance under sensor-near noise. They have the lowest and the highest clean accuracy in the
CIFAR-100 pool, so the rebound does not follow classifier accuracy.

\begin{table}[htbp]
\centering

\caption{Concurrent protocol (Section~\ref{sec:exp_concurrent}): AUROC between each score on the corrupted frame and per-frame correctness, computed per model over all severity levels and averaged over the five models per dataset. Abbreviations as in Table~\ref{tab:predictive_baselines}. $\bar n$: frames per row ($|S|$ times the number of severity levels); Aggregated: per model pooled over all nine types~\eqref{eq:agg_conc}, then averaged. Bold: best per row and dataset. The under-converged GTSRB control is reported in Table~\ref{tab:concurrent_wrn_ctrl}.}
\label{tab:concurrent_averaged_with_rec}
\scriptsize
\setlength{\tabcolsep}{2.2pt}
\begin{tabular}{l r ccccccc r ccccccc}
\toprule
 & \multicolumn{8}{c}{GTSRB} & \multicolumn{8}{c}{CIFAR-100} \\
\cmidrule(lr){2-9}\cmidrule(lr){10-17}
Corruption & $n$ & $\dstar$ & MSP & Entr & Enrg & ODIN & Doct & Rec & $n$ & $\dstar$ & MSP & Entr & Enrg & ODIN & Doct & Rec \\
\midrule
Salt-and-Pepper & 30629 & 0.90 & \textbf{0.93} & \textbf{0.93} & \textbf{0.93} & \textbf{0.93} & \textbf{0.93} & 0.87 & 33170 & 0.55 & 0.60 & 0.60 & 0.64 & 0.61 & 0.60 & \textbf{0.83} \\
Gaussian        & 30629 & 0.91 & \textbf{0.93} & \textbf{0.93} & \textbf{0.93} & \textbf{0.93} & \textbf{0.93} & 0.85 & 33170 & 0.57 & 0.61 & 0.62 & 0.65 & 0.61 & 0.62 & \textbf{0.83} \\
Shot Noise      & 30629 & 0.94 & \textbf{0.95} & \textbf{0.95} & 0.93 & 0.92 & \textbf{0.95} & 0.84 & 33170 & 0.62 & 0.66 & 0.66 & 0.69 & 0.62 & 0.66 & \textbf{0.79} \\
Fog             & 19143 & 0.69 & \textbf{0.71} & \textbf{0.71} & 0.68 & 0.67 & \textbf{0.71} & 0.42 & 20731 & \textbf{0.66} & 0.65 & 0.64 & 0.64 & 0.55 & 0.65 & 0.47 \\
Motion Blur     & 19143 & 0.92 & 0.93 & \textbf{0.94} & 0.91 & 0.89 & 0.93 & 0.40 & 20731 & \textbf{0.73} & 0.68 & 0.68 & 0.69 & 0.55 & 0.68 & 0.47 \\
Snow            & 19143 & 0.88 & \textbf{0.90} & \textbf{0.90} & 0.88 & 0.88 & \textbf{0.90} & 0.54 & 20731 & \textbf{0.78} & 0.76 & 0.76 & 0.76 & 0.64 & 0.76 & 0.50 \\
Spatter         & 19143 & 0.95 & \textbf{0.96} & \textbf{0.96} & 0.91 & 0.90 & \textbf{0.96} & 0.51 & 20731 & \textbf{0.85} & 0.81 & 0.81 & 0.81 & 0.61 & 0.81 & 0.54 \\
Frost           & 19143 & 0.87 & \textbf{0.89} & \textbf{0.89} & 0.88 & 0.86 & \textbf{0.89} & 0.39 & 20731 & \textbf{0.75} & 0.71 & 0.71 & 0.73 & 0.58 & 0.71 & 0.43 \\
Brightness      & 19143 & 0.93 & \textbf{0.94} & \textbf{0.94} & 0.91 & 0.90 & \textbf{0.94} & 0.50 & 20731 & \textbf{0.84} & 0.79 & 0.79 & 0.80 & 0.62 & 0.79 & 0.54 \\
\midrule
Aggregated      & 206744 & 0.90 & \textbf{0.92} & \textbf{0.92} & 0.91 & 0.90 & \textbf{0.92} & 0.50 & 223895 & 0.68 & 0.68 & 0.68 & \textbf{0.71} & 0.60 & 0.68 & 0.64 \\
\bottomrule
\end{tabular}
\end{table}

\subsection{Ablation of the Denominator}
\label{sec:res_ablation}

Tables~\ref{tab:ablation_radius} and~\ref{tab:ablation_corruption} compare $\dstar$~\eqref{eq:dstar} with the raw margin $\gamma$~\eqref{eq:margin} and the single-logit surrogate $\dstarnull$~\eqref{eq:dstar0}. Against the attack-measured flip distance, $\dstar$ ranks first for each model and dataset (Table~\ref{tab:ablation_radius}). Its Spearman correlation with the FAB flip distance exceeds that of $\gamma$ by $0.05$ to $0.09$ on GTSRB and by $0.10$ to $0.16$ on CIFAR-100, and the AUROC values follow the same order.

Compared with $\dstarnull$, $\dstar$ needs a smaller safety factor. The outlier-robust ratio $s_{99}$ against the line search decreases for each model, most on CIFAR-100, where it falls from $93.4$ to $21.1$ for the WRN-28-10. The maximum $s_{\mathrm{req}}$ in Table~\ref{tab:conserv} decreases in the same way. It is infinite for both scores only on the CIFAR-100 Swin-VAE, where one sample lies numerically on the decision boundary. The uncalibrated violation rate against the line search is also lower for $\dstar$, except on the GTSRB Swin-VAE. After division by $s_{\mathrm{cal}}$, at most $0.7$ percent of the samples are violations against the line search. This is below $\alpha$ because $s_{\mathrm{cal}}$ is calibrated against PGD, which finds smaller radii than the line search.

In the predictive protocol, $\dstar$ improves on $\gamma$ by $0.04$ to $0.06$ Spearman on CIFAR-100, and $\dstarnull$ lies close to $\dstar$ (Table~\ref{tab:ablation_corruption}). On GTSRB, the three scores differ by at most $0.015$. Most of the lead of $\dstar$ over the baselines on CIFAR-100 (Section~\ref{sec:res_predictive}) is already present in $\gamma$. On four of the five models, $\gamma$ alone exceeds the best label-free baseline by $0.13$ to $0.17$. On the C-VAE, $\gamma$ and the best baseline are on par, so there the lead of $\dstar$ comes from the denominator. On GTSRB, $\gamma$ is on par with the best logit-based baseline.

In the concurrent protocol, $\gamma$ reaches the highest AUROC on nine of the ten model--dataset pairs and lies above $\dstar$ on all ten, by $0.007$ to $0.055$. $\dstarnull$ mostly lies in between and ranks first only on the CIFAR-100 C-VAE. Normalising by the margin gradient thus costs a small amount of concurrent AUROC.

\begin{table*}[t]
\centering

\caption{Denominator ablation against the attack-measured flip distance for the raw margin $\gamma$~\eqref{eq:margin}, the single-logit surrogate $\dstarnull$~\eqref{eq:dstar0} and $\dstar$~\eqref{eq:dstar}. Spearman and AUROC are measured against $t^{\mathrm{FAB}}$, violation rate and $s_{99}$ (the $99$th percentile of $\hat t/t^{\mathrm{LS}}$) against $t^{\mathrm{LS}}$. The latter two are not defined for $\gamma$, which is not a length. Uncalibrated columns use $s=1$. Dividing by $s_{\mathrm{cal}}$ does not change the ranking, so the ranking columns have no entry for $\dstar/s_{\mathrm{cal}}$. Bold marks the best value per row and metric.}
\label{tab:ablation_radius}
\scriptsize
\setlength{\tabcolsep}{3.5pt}
\begin{tabular}{l ccc ccc ccc cc}
\toprule
 & \multicolumn{3}{c}{$\spearman$ vs.\ $t^{\mathrm{FAB}}$}
 & \multicolumn{3}{c}{AUROC vs.\ $t^{\mathrm{FAB}}$}
 & \multicolumn{3}{c}{Violation rate (LS)}
 & \multicolumn{2}{c}{$s_{99}$ (LS)} \\
\cmidrule(lr){2-4}\cmidrule(lr){5-7}\cmidrule(lr){8-10}\cmidrule(lr){11-12}
Model & $\gamma$ & $\dstarnull$ & $\dstar$
      & $\gamma$ & $\dstarnull$ & $\dstar$
      & $\dstarnull$ & $\dstar$ & $\dstar/s_{\mathrm{cal}}$
      & $\dstarnull$ & $\dstar$ \\
\midrule
\multicolumn{12}{l}{\textit{GTSRB}} \\
$\beta$-VAE      & 0.901 & 0.904 & \textbf{0.953} & 0.950 & 0.942 & \textbf{0.970} & 0.417 & 0.246 & \textbf{0.007} & 1.976 & \textbf{1.371} \\
Swin-VAE         & 0.837 & 0.849 & \textbf{0.929} & 0.921 & 0.917 & \textbf{0.959} & 0.491 & 0.552 & \textbf{0.000} & 2.243 & \textbf{1.554} \\
AE ($\beta{=}0$) & 0.892 & 0.916 & \textbf{0.941} & 0.935 & 0.948 & \textbf{0.964} & 0.457 & 0.355 & \textbf{0.000} & 2.096 & \textbf{1.412} \\
C-VAE            & 0.900 & 0.923 & \textbf{0.952} & 0.936 & 0.948 & \textbf{0.962} & 0.431 & 0.292 & \textbf{0.007} & 1.891 & \textbf{1.353} \\
WRN-28-10        & 0.867 & 0.891 & \textbf{0.951} & 0.926 & 0.930 & \textbf{0.970} & 0.376 & 0.173 & \textbf{0.000} & 2.163 & \textbf{1.338} \\
\midrule
\multicolumn{12}{l}{\textit{CIFAR-100}} \\
$\beta$-VAE      & 0.735 & 0.830 & \textbf{0.883} & 0.850 & 0.910 & \textbf{0.928} & 0.930 & 0.845 & \textbf{0.005} & 62.727 & \textbf{12.128} \\
Swin-VAE         & 0.834 & 0.888 & \textbf{0.933} & 0.899 & 0.948 & \textbf{0.958} & 0.919 & 0.796 & \textbf{0.000} & 25.827 & \textbf{6.305} \\
AE ($\beta{=}0$) & 0.694 & 0.805 & \textbf{0.856} & 0.829 & 0.899 & \textbf{0.911} & 0.945 & 0.853 & \textbf{0.000} & 63.202 & \textbf{15.820} \\
C-VAE            & 0.825 & 0.905 & \textbf{0.933} & 0.895 & 0.950 & \textbf{0.961} & 0.908 & 0.772 & \textbf{0.000} & 22.971 & \textbf{5.170} \\
WRN-28-10        & 0.758 & 0.793 & \textbf{0.886} & 0.873 & 0.889 & \textbf{0.943} & 0.909 & 0.787 & \textbf{0.000} & 93.422 & \textbf{21.050} \\
\bottomrule
\end{tabular}
\end{table*}

\begin{table}[t]
\centering
\caption{Denominator ablation on the predictive and concurrent protocols (Sections~\ref{sec:exp_predictive} and~\ref{sec:exp_concurrent}), per model and pooled over all nine corruption types as in~\eqref{eq:agg_pred} and~\eqref{eq:agg_conc}. Predictive: Spearman correlation with the critical severity over uncensored samples. Concurrent: AUROC with respect to per-frame correctness. Scores as in Table~\ref{tab:ablation_radius}; $\dstar/s_{\mathrm{cal}}$ has the same ranking as $\dstar$ and is omitted. Bold marks the best value per row and protocol.}
\label{tab:ablation_corruption}
\scriptsize
\setlength{\tabcolsep}{5pt}
\begin{tabular}{l ccc ccc}
\toprule
 & \multicolumn{3}{c}{Predictive $\spearman$}
 & \multicolumn{3}{c}{Concurrent AUROC} \\
\cmidrule(lr){2-4}\cmidrule(lr){5-7}
Model & $\gamma$ & $\dstarnull$ & $\dstar$ & $\gamma$ & $\dstarnull$ & $\dstar$ \\
\midrule
\multicolumn{7}{l}{\textit{GTSRB}} \\
$\beta$-VAE      & \textbf{0.291} & 0.284 & 0.287 & \textbf{0.917} & 0.912 & 0.910 \\
Swin-VAE         & 0.325 & 0.315 & \textbf{0.328} & \textbf{0.914} & 0.899 & 0.897 \\
AE ($\beta{=}0$) & 0.239 & 0.247 & \textbf{0.249} & \textbf{0.918} & 0.910 & 0.903 \\
C-VAE            & \textbf{0.280} & \textbf{0.280} & 0.278 & \textbf{0.920} & 0.913 & 0.910 \\
WRN-28-10        & 0.268 & 0.273 & \textbf{0.283} & \textbf{0.897} & 0.878 & 0.871 \\
\midrule
\multicolumn{7}{l}{\textit{CIFAR-100}} \\
$\beta$-VAE      & 0.254 & \textbf{0.316} & 0.314 & \textbf{0.755} & 0.720 & 0.713 \\
Swin-VAE         & 0.323 & 0.360 & \textbf{0.367} & \textbf{0.779} & 0.767 & 0.746 \\
AE ($\beta{=}0$) & 0.235 & 0.276 & \textbf{0.291} & \textbf{0.771} & 0.728 & 0.716 \\
C-VAE            & 0.272 & 0.311 & \textbf{0.315} & 0.578 & \textbf{0.583} & 0.571 \\
WRN-28-10        & 0.258 & 0.312 & \textbf{0.313} & \textbf{0.680} & 0.640 & 0.629 \\
\bottomrule
\end{tabular}
\end{table}

\section{Discussion}
\label{sec:discussion}

\paragraph{E1 Calibration.} Uncalibrated, $\dstar$ overestimates the flip distance found by PGD on most samples, so the first-order estimate alone cannot serve as a conservative distance. Division by $s$ corrects this relative to the reference, and on the held-out split the empirical coverage lies within about $2\sigma$ of the target for each model and $\alpha$ (Table~\ref{tab:coverage}). After calibration, $\dstar(x)/s$ is a per-frame estimate of the distance in the input space with a coverage statement attached, and it can be compared with a budget $\varepsilon_{\mathrm{op}}$ in the same units. On GTSRB, for example, $\dstar/s=1$ corresponds to a uniform change of each of the $49\,152$ pixel values by about $0.0045$, slightly more than one gray level.

The coverage statement holds relative to PGD. The sharper FAB reference finds a closer boundary on most samples, so a factor calibrated against FAB would be larger. Since every attack only upper-bounds the true radius $\rho$, $\dstar(x)/s$ remains a screening value and does not guarantee that no class change occurs within this distance (Remark~\ref{rem:caveat}). The statement also covers only clean, correctly classified inputs, which on CIFAR-100 excludes between a quarter and a third of the sample. Finally, $s$ varies with dataset and architecture, from $1.52$ to $1.65$ on GTSRB to as much as $24.26$ on CIFAR-100, and must therefore be re-established for each model and deployment setting.

\paragraph{E2 Runtime.} Computing $\dstar$ requires one forward and one backward pass, whereas the reference attacks take up to $1000$ steps per restart and run only once per model, offline, for calibration. The mean latency is at most $15.22$\,ms, for the Swin-VAE on GTSRB, and even there $95\%$ of the frames are processed within $17.4$\,ms, well within the $33$\,ms budget of a $30$\,FPS cycle (Section~\ref{sec:res_conserv}).

Evaluating $\dstar$ only for the top-2 pair keeps this at a single backward pass. The full minimum over all classes would instead require $C$ forward and backward passes (Section~\ref{sec:implementierung}). The price is a larger safety factor, while the coverage guarantee is unaffected. The increase is negligible on GTSRB, but on CIFAR-100 the full minimum would make the $99$th-percentile factor $1.4$ to $2.7$ times smaller (Table~\ref{tab:top2_vs_full}). On datasets with many classes, a monitor based on $\dstar/s$ therefore tends to report smaller distances and, for a fixed budget $\varepsilon_{\mathrm{op}}$, raises alarms earlier and more often, including more false alarms.

\paragraph{E3 Prediction.} The clean-frame value of $\dstar$ indicates which samples tend to fail first, but with correlations mostly between $0.3$ and $0.6$ it does not predict the severity at which an individual sample flips (Section~\ref{sec:res_predictive}). Since the ordering holds for every corruption type, it does not require knowing which degradation will occur, which is the situation at deployment. A monitor could therefore use $\dstar$ on a frame recorded under good conditions to identify fragile inputs before degradation sets in, but not to forecast when they will fail. The comparison with the baselines needs a qualification. On four of the five CIFAR-100 models, most of the lead of $\dstar$ is already present in the raw margin $\gamma$ (Table~\ref{tab:ablation_corruption}). The clean-frame advantage is therefore largely an advantage of the top-2 margin over the other ways of condensing the logits, and only to a smaller part one of the input-space normalisation. On GTSRB, the logit-based scores are on par with $\gamma$ and $\dstar$. The two datasets differ in the number of classes, the input resolution and the clean accuracy, and the present data cannot attribute the difference to any one of them.

\paragraph{E4 Tracking.} On GTSRB, $\dstar$ separates correct from incorrect predictions on the degraded frame well, although the best logit-based scores do so slightly better. On CIFAR-100, the answer depends on the corruption family (Section~\ref{sec:res_concurrent}). Under structured and weather corruptions, $\dstar$ is the strongest label-free score on at least five of the six types for four of the five models, and its mean follows accuracy across severity levels. Under sensor-near noise, the logit-based scores and reconstruction error separate better, and the mean $\dstar$ rises as accuracy falls on salt-and-pepper for all five models and on all three noise types for two of them. As a ranking of frames, $\dstar$ thus improves on the logit-based scores only for structured and weather corruptions on CIFAR-100. Whether its mean tracks accuracy has to be checked for each model and corruption family before deployment.

The rebound is possible because of what $\dstar$ measures. As the distance of the current prediction to the nearest boundary, it tracks correctness only while the degraded frame stays in the region of the correct class. The data admit two readings of why $\dstar$ nevertheless grows under noise. Unstructured noise may move the input deeper into the region of a wrong class, so that the distance to the nearest boundary grows while the prediction is wrong. Alternatively, heavy high-frequency noise may shrink the margin gradient faster than the margin and thereby raise the quotient~\eqref{eq:dstar} without such a displacement. Tracking $\gamma$ and the margin-gradient norm separately across the severity scale would distinguish the two (Section~\ref{sec:conclusion}). For a deployed monitor, both readings have the same consequence: under unstructured noise, a large $\dstar$ does not indicate a correct prediction.

\paragraph{E5 Denominator.} The margin-gradient denominator improves $\dstar$ as an estimate of the boundary distance. Against the attack-measured flip distance, $\dstar$ ranks better than $\gamma$ and $\dstarnull$, and it requires a smaller safety factor than $\dstarnull$, consistent with Proposition~\ref{prop:anti} (Section~\ref{sec:res_ablation}). For ranking frames by their risk of failure, its contribution is small. In the predictive protocol, it adds a small gain over $\gamma$ on CIFAR-100 and no consistent gain on GTSRB, and in the concurrent protocol $\gamma$ ranks frames better, by up to $5.5$ AUROC points. We retain the denominator because it makes $\dstar$ a per-frame estimate of the distance in the input space, which the logit margin $\gamma$ is not.

\section{Conclusion and Future Work}
\label{sec:conclusion}

We introduced FARRMAC, a runtime monitor that estimates the distance to the nearest decision boundary to first order in a single backward pass and calibrates it conformally. Unlike the single-logit surrogate, $\dstar$ accounts for the gradient of the competing logit (Proposition~\ref{prop:anti}). $\dstar(x)/s$ receives a distribution-free coverage guarantee with respect to the attack-measured flip distance (Theorem~\ref{satz:coverage}). We evaluated three CNN families with different regularisation, a ResNet (WRN-28-10) and a Swin Transformer on GTSRB and CIFAR-100 with nine corruptions each. From the clean frame, $\dstar$ orders the severity at which a sample flips, and under structured and weather corruptions its mean follows the degradation. A single evaluation fits into a real-time budget. In pure separation of correctly and incorrectly classified frames, the best logit-based score leads on GTSRB and in the CIFAR-100 aggregate. $\dstar$ is, however, the only score tested that estimates the distance to the decision boundary per frame in input-space units, with a coverage statement relative to an explicit attack.

The CIFAR-100 stress test exposed three limitations. The calibrated safety factor does not transfer across datasets, and on CIFAR-100 not across architectures (Section~\ref{sec:res_conserv}). Monotone tracking between $\dstar$ and accuracy fails for unstructured noise on CIFAR-100, on salt-and-pepper for all five models and on all three noise types for two of them, irrespective of classifier accuracy (Section~\ref{sec:res_concurrent}). And the structured-corruption advantage of $\dstar$ holds on at least five of the six types for four of the five architectures and is absent on the C-VAE (Section~\ref{sec:res_concurrent}). The denominator ablation adds a fourth point: the raw logit margin ranks frames slightly better in the concurrent protocol, so the case for the margin-gradient correction rests on the per-frame distance estimate it provides (Section~\ref{sec:res_ablation}). Deploying the monitor therefore requires a validation pass per model and per corruption family in addition to the calibration run.

The rebound also points to a complementarity between signal families. On the sensor-near noise types, where $\dstar$ fails on CIFAR-100, reconstruction error is the strongest score, while it falls below chance on fog, motion blur and frost, where $\dstar$ leads. The two signal families therefore fail on disjoint corruption families, which suggests reading the geometric and the density view as answers to different questions about the same frame. The density view asks whether the model may be trusted at this point at all; the geometric view asks how far the current answer is from changing. A runtime monitor built on the second needs a runtime-observable condition that tells it when the model can be trusted at all, and the complementary failure pattern makes a density-style signal a candidate for that role.

Two directions follow directly from the limitations above. The coverage guarantee currently holds only under clean-calibration exchangeability, and extending it to corruption-induced shift is the obvious next step, for which the weighted and adaptive conformal literature is the natural starting point. Tracking the margin and the margin-gradient norm independently across the severity scale would decide whether the rebound reflects a displacement of the input or an artifact of the quotient.

Beyond these, several questions remain open. How the calibrated score relates to a certified lower bound on $\rho$ is untested here, and comparing the two on a verifiable subset is the direct route to a $\rho$-relative statement. An evaluation at larger scale and resolution would show whether the differences between datasets and architectures that we observe persist or reflect model capacity. Scale also bears on the top-2 implementation itself. Table~\ref{tab:top2_vs_full} shows the gap to the full minimum widening from $C=43$ on GTSRB to $C=100$ on CIFAR-100, and a further increase is to be expected at the $C=1000$ of ImageNet, where the calibrated factor would have to absorb a correspondingly larger share. Whether the predictive and concurrent behaviour of $\dstar$ carries over to that regime requires an evaluation at that scale. The calibrated distance has yet to be integrated into an actual downstream decision layer, which is where its unit would matter. Finally, the complementary failure pattern suggests testing whether a density-style signal can serve as the runtime gate sketched above.

\clearpage
\appendix 

\begin{landscape}
\section{Tables}
\label{app:tables}

\begin{table}[htbp]
\centering
\caption{Predictive protocol per corruption type for the $\beta$-VAE, with columns as in Table~\ref{tab:predictive_baselines} and $n$ given for this model. Bold marks the best score per row and dataset block, excluding Rec and $\dstar_{\mathrm{all}}$.}
\label{tab:predictive_bvae}
\scriptsize
\setlength{\tabcolsep}{2.2pt}
\begin{tabular}{l r cccccccc r cccccccc}
\toprule
 & \multicolumn{9}{c}{GTSRB} & \multicolumn{9}{c}{CIFAR-100} \\
\cmidrule(lr){2-10}\cmidrule(lr){11-19}
Corruption & $n$ & $\dstar$ & MSP & Entr & Enrg & ODIN & Doct & Rec & $\dstar_{\mathrm{all}}$ & $n$ & $\dstar$ & MSP & Entr & Enrg & ODIN & Doct & Rec & $\dstar_{\mathrm{all}}$ \\
\midrule
Salt-and-Pepper & 3183 & \textbf{0.612} & 0.589 & 0.609 & \textbf{0.612} & 0.586 & 0.589 & $-$0.280 & 0.617 & 4247 & \textbf{0.370} & 0.022 & 0.011 & 0.072 & $-$0.177 & 0.021 & $-$0.218 & 0.364 \\
Gaussian        & 2732 & \textbf{0.578} & 0.528 & 0.545 & 0.545 & 0.517 & 0.528 & $-$0.232 & 0.656 & 4251 & \textbf{0.395} & 0.040 & 0.028 & 0.072 & $-$0.191 & 0.040 & $-$0.218 & 0.391 \\
Shot            & 972 & \textbf{0.513} & \textbf{0.513} & 0.511 & 0.394 & 0.371 & \textbf{0.513} & 0.070 & 0.470 & 4239 & \textbf{0.398} & 0.037 & 0.025 & 0.078 & $-$0.192 & 0.037 & $-$0.200 & 0.391 \\
Fog             & 3441 & 0.404 & 0.394 & 0.424 & \textbf{0.441} & 0.424 & 0.394 & $-$0.232 & 0.486 & 4220 & \textbf{0.309} & $-$0.008 & $-$0.019 & 0.083 & $-$0.178 & $-$0.009 & $-$0.118 & 0.301 \\
Motion-Blur     & 1093 & 0.396 & 0.393 & \textbf{0.400} & 0.311 & 0.295 & 0.393 & $-$0.002 & 0.390 & 3966 & \textbf{0.314} & 0.010 & $-$0.001 & 0.104 & $-$0.196 & 0.010 & 0.083 & 0.326 \\
Snow            & 1717 & 0.483 & 0.503 & \textbf{0.508} & 0.472 & 0.445 & 0.503 & $-$0.220 & 0.576 & 3780 & \textbf{0.422} & 0.064 & 0.050 & 0.166 & $-$0.202 & 0.064 & $-$0.135 & 0.451 \\
Spatter         & 517 & \textbf{0.403} & 0.346 & 0.346 & 0.340 & 0.287 & 0.346 & $-$0.383 & 0.463 & 2705 & \textbf{0.524} & 0.228 & 0.210 & 0.304 & $-$0.117 & 0.228 & $-$0.115 & 0.524 \\
Frost           & 1708 & 0.417 & 0.435 & \textbf{0.448} & 0.444 & 0.430 & 0.435 & $-$0.100 & 0.545 & 3732 & \textbf{0.417} & 0.069 & 0.056 & 0.177 & $-$0.192 & 0.069 & $-$0.069 & 0.466 \\
Brightness      & 681 & 0.482 & 0.501 & \textbf{0.502} & 0.453 & 0.435 & 0.501 & $-$0.070 & 0.349 & 2451 & \textbf{0.479} & 0.229 & 0.217 & 0.321 & $-$0.105 & 0.229 & 0.028 & 0.448 \\
\midrule
Aggregated      & 16044 & 0.287 & 0.286 & \textbf{0.292} & 0.278 & 0.265 & 0.286 & $-$0.098 & 0.330 & 33591 & \textbf{0.314} & 0.065 & 0.055 & 0.119 & $-$0.135 & 0.064 & $-$0.086 & 0.341 \\
\bottomrule
\end{tabular}
\end{table}

\begin{table}[htbp]
\centering
\caption{Predictive protocol per corruption type for the Swin-VAE, with columns as in Table~\ref{tab:predictive_baselines} and $n$ given for this model. Bold marks the best score per row and dataset block, excluding Rec and $\dstar_{\mathrm{all}}$.}
\label{tab:predictive_swin}
\scriptsize
\setlength{\tabcolsep}{2.2pt}
\begin{tabular}{l r cccccccc r cccccccc}
\toprule
 & \multicolumn{9}{c}{GTSRB} & \multicolumn{9}{c}{CIFAR-100} \\
\cmidrule(lr){2-10}\cmidrule(lr){11-19}
Corruption & $n$ & $\dstar$ & MSP & Entr & Enrg & ODIN & Doct & Rec & $\dstar_{\mathrm{all}}$ & $n$ & $\dstar$ & MSP & Entr & Enrg & ODIN & Doct & Rec & $\dstar_{\mathrm{all}}$ \\
\midrule
Salt-and-Pepper & 3548 & \textbf{0.626} & 0.490 & 0.609 & 0.608 & 0.577 & 0.490 & $-$0.294 & 0.627 & 4047 & \textbf{0.458} & 0.212 & 0.176 & 0.119 & $-$0.075 & 0.211 & $-$0.212 & 0.456 \\
Gaussian        & 3225 & \textbf{0.584} & 0.471 & 0.564 & 0.558 & 0.527 & 0.471 & $-$0.272 & 0.599 & 4041 & \textbf{0.481} & 0.223 & 0.188 & 0.137 & $-$0.091 & 0.222 & $-$0.234 & 0.482 \\
Shot            & 1447 & \textbf{0.511} & 0.464 & 0.496 & 0.440 & 0.421 & 0.464 & 0.009 & 0.538 & 4004 & \textbf{0.492} & 0.243 & 0.209 & 0.178 & $-$0.061 & 0.242 & $-$0.228 & 0.493 \\
Fog             & 3432 & 0.362 & 0.260 & 0.352 & \textbf{0.365} & 0.343 & 0.260 & $-$0.280 & 0.453 & 4015 & \textbf{0.283} & 0.070 & 0.044 & 0.021 & $-$0.111 & 0.069 & $-$0.054 & 0.285 \\
Motion-Blur     & 917 & \textbf{0.383} & 0.328 & 0.352 & 0.291 & 0.280 & 0.328 & 0.009 & 0.388 & 3650 & \textbf{0.418} & 0.158 & 0.118 & 0.124 & $-$0.137 & 0.157 & 0.044 & 0.427 \\
Snow            & 1552 & 0.460 & 0.438 & \textbf{0.480} & 0.472 & 0.453 & 0.438 & $-$0.171 & 0.547 & 3478 & \textbf{0.425} & 0.228 & 0.195 & 0.195 & $-$0.043 & 0.227 & $-$0.125 & 0.433 \\
Spatter         & 540 & 0.372 & 0.383 & \textbf{0.401} & 0.397 & 0.361 & 0.383 & $-$0.374 & 0.455 & 2343 & \textbf{0.533} & 0.395 & 0.369 & 0.335 & 0.105 & 0.394 & $-$0.071 & 0.548 \\
Frost           & 1565 & 0.404 & 0.391 & \textbf{0.418} & 0.402 & 0.388 & 0.391 & $-$0.065 & 0.531 & 3506 & \textbf{0.401} & 0.220 & 0.187 & 0.188 & $-$0.057 & 0.219 & $-$0.046 & 0.452 \\
Brightness      & 590 & \textbf{0.454} & 0.419 & 0.433 & 0.374 & 0.369 & 0.419 & 0.027 & 0.326 & 2436 & \textbf{0.470} & 0.357 & 0.327 & 0.326 & 0.077 & 0.356 & $-$0.001 & 0.462 \\
\midrule
Aggregated      & 16816 & \textbf{0.328} & 0.282 & 0.325 & 0.318 & 0.302 & 0.282 & $-$0.137 & 0.351 & 31520 & \textbf{0.367} & 0.198 & 0.172 & 0.153 & $-$0.035 & 0.198 & $-$0.088 & 0.390 \\
\bottomrule
\end{tabular}
\end{table}

\end{landscape}

\begin{landscape}

\begin{table}[htbp]
\centering
\caption{Predictive protocol per corruption type for the AE ($\beta=0$), with columns as in Table~\ref{tab:predictive_baselines} and $n$ given for this model. Bold marks the best score per row and dataset block, excluding Rec and $\dstar_{\mathrm{all}}$.}
\label{tab:predictive_ae}
\scriptsize
\setlength{\tabcolsep}{2.2pt}
\begin{tabular}{l r cccccccc r cccccccc}
\toprule
 & \multicolumn{9}{c}{GTSRB} & \multicolumn{9}{c}{CIFAR-100} \\
\cmidrule(lr){2-10}\cmidrule(lr){11-19}
Corruption & $n$ & $\dstar$ & MSP & Entr & Enrg & ODIN & Doct & Rec & $\dstar_{\mathrm{all}}$ & $n$ & $\dstar$ & MSP & Entr & Enrg & ODIN & Doct & Rec & $\dstar_{\mathrm{all}}$ \\
\midrule
Salt-and-Pepper & 3143 & 0.606 & 0.603 & \textbf{0.620} & 0.599 & 0.575 & 0.603 & $-$0.305 & 0.609 & 4217 & \textbf{0.343} & 0.000 & $-$0.013 & $-$0.059 & $-$0.211 & 0.000 & $-$0.228 & 0.342 \\
Gaussian        & 2624 & \textbf{0.550} & 0.522 & 0.538 & 0.507 & 0.481 & 0.522 & $-$0.253 & 0.624 & 4217 & \textbf{0.360} & $-$0.013 & $-$0.026 & $-$0.032 & $-$0.237 & $-$0.013 & $-$0.209 & 0.358 \\
Shot            & 792 & \textbf{0.481} & 0.479 & 0.479 & 0.341 & 0.317 & 0.479 & 0.018 & 0.446 & 4201 & \textbf{0.349} & $-$0.021 & $-$0.034 & $-$0.012 & $-$0.246 & $-$0.021 & $-$0.184 & 0.344 \\
Fog             & 3520 & 0.401 & 0.383 & 0.415 & \textbf{0.420} & 0.404 & 0.383 & $-$0.220 & 0.471 & 4184 & \textbf{0.309} & 0.000 & $-$0.013 & 0.022 & $-$0.192 & 0.000 & $-$0.119 & 0.315 \\
Motion-Blur     & 936 & \textbf{0.360} & 0.334 & 0.345 & 0.250 & 0.238 & 0.334 & $-$0.001 & 0.362 & 3937 & \textbf{0.310} & 0.011 & 0.000 & 0.074 & $-$0.191 & 0.011 & 0.067 & 0.309 \\
Snow            & 1775 & 0.495 & \textbf{0.503} & 0.501 & 0.467 & 0.439 & \textbf{0.503} & $-$0.243 & 0.556 & 3821 & \textbf{0.391} & 0.036 & 0.020 & 0.117 & $-$0.216 & 0.035 & $-$0.099 & 0.422 \\
Spatter         & 454 & \textbf{0.404} & 0.330 & 0.330 & 0.293 & 0.228 & 0.329 & $-$0.419 & 0.429 & 2700 & \textbf{0.483} & 0.202 & 0.182 & 0.269 & $-$0.170 & 0.201 & $-$0.105 & 0.501 \\
Frost           & 1825 & 0.400 & 0.423 & \textbf{0.426} & 0.409 & 0.398 & 0.423 & $-$0.126 & 0.523 & 3703 & \textbf{0.371} & 0.049 & 0.034 & 0.109 & $-$0.211 & 0.049 & $-$0.060 & 0.426 \\
Brightness      & 863 & \textbf{0.482} & 0.477 & 0.476 & 0.434 & 0.415 & 0.477 & $-$0.149 & 0.359 & 2350 & \textbf{0.462} & 0.180 & 0.164 & 0.264 & $-$0.137 & 0.180 & 0.034 & 0.434 \\
\midrule
Aggregated      & 15932 & \textbf{0.249} & 0.240 & 0.240 & 0.226 & 0.213 & 0.240 & $-$0.104 & 0.306 & 33330 & \textbf{0.291} & 0.042 & 0.031 & 0.066 & $-$0.156 & 0.042 & $-$0.084 & 0.320 \\
\bottomrule
\end{tabular}
\end{table}

\begin{table}[htbp]
\centering
\caption{Predictive protocol per corruption type for the C-VAE, with columns as in Table~\ref{tab:predictive_baselines} and $n$ given for this model. Bold marks the best score per row and dataset block, excluding Rec and $\dstar_{\mathrm{all}}$.}
\label{tab:predictive_cvae}
\scriptsize
\setlength{\tabcolsep}{2.2pt}
\begin{tabular}{l r cccccccc r cccccccc}
\toprule
 & \multicolumn{9}{c}{GTSRB} & \multicolumn{9}{c}{CIFAR-100} \\
\cmidrule(lr){2-10}\cmidrule(lr){11-19}
Corruption & $n$ & $\dstar$ & MSP & Entr & Enrg & ODIN & Doct & Rec & $\dstar_{\mathrm{all}}$ & $n$ & $\dstar$ & MSP & Entr & Enrg & ODIN & Doct & Rec & $\dstar_{\mathrm{all}}$ \\
\midrule
Salt-and-Pepper & 3173 & \textbf{0.634} & 0.584 & 0.621 & 0.615 & 0.585 & 0.584 & $-$0.303 & 0.643 & 3522 & \textbf{0.363} & 0.284 & 0.283 & 0.146 & 0.180 & 0.285 & $-$0.136 & 0.362 \\
Gaussian        & 2592 & \textbf{0.586} & 0.544 & 0.568 & 0.551 & 0.520 & 0.544 & $-$0.266 & 0.638 & 3521 & \textbf{0.396} & 0.307 & 0.295 & 0.135 & 0.160 & 0.307 & $-$0.165 & 0.393 \\
Shot            & 908 & 0.463 & \textbf{0.472} & 0.471 & 0.370 & 0.347 & \textbf{0.472} & 0.032 & 0.487 & 3524 & \textbf{0.391} & 0.300 & 0.289 & 0.151 & 0.151 & 0.300 & $-$0.132 & 0.389 \\
Fog             & 3438 & 0.453 & 0.408 & 0.452 & \textbf{0.461} & 0.441 & 0.408 & $-$0.237 & 0.533 & 3546 & \textbf{0.281} & 0.232 & 0.207 & $-$0.015 & 0.063 & 0.231 & $-$0.090 & 0.285 \\
Motion-Blur     & 1009 & \textbf{0.334} & 0.320 & 0.331 & 0.286 & 0.271 & 0.320 & 0.016 & 0.326 & 3344 & \textbf{0.365} & 0.263 & 0.224 & $-$0.084 & $-$0.005 & 0.263 & 0.037 & 0.375 \\
Snow            & 1733 & 0.525 & \textbf{0.536} & \textbf{0.536} & 0.522 & 0.491 & \textbf{0.536} & $-$0.173 & 0.601 & 3291 & \textbf{0.373} & 0.370 & 0.369 & 0.277 & 0.269 & 0.371 & $-$0.071 & 0.406 \\
Spatter         & 505 & \textbf{0.363} & 0.297 & 0.301 & 0.355 & 0.304 & 0.297 & $-$0.479 & 0.446 & 2601 & \textbf{0.510} & 0.476 & 0.462 & 0.286 & 0.309 & 0.473 & $-$0.119 & 0.521 \\
Frost           & 1764 & 0.433 & 0.486 & \textbf{0.490} & 0.483 & 0.472 & 0.486 & $-$0.112 & 0.587 & 3262 & \textbf{0.398} & 0.367 & 0.357 & 0.158 & 0.201 & 0.368 & $-$0.010 & 0.434 \\
Brightness      & 657 & 0.450 & \textbf{0.473} & 0.469 & 0.418 & 0.406 & \textbf{0.473} & $-$0.073 & 0.355 & 2336 & 0.426 & 0.438 & \textbf{0.442} & 0.332 & 0.362 & 0.439 & 0.097 & 0.454 \\
\midrule
Aggregated      & 15779 & 0.278 & 0.273 & \textbf{0.281} & 0.273 & 0.260 & 0.273 & $-$0.109 & 0.326 & 28947 & \textbf{0.315} & 0.272 & 0.262 & 0.122 & 0.150 & 0.272 & $-$0.056 & 0.345 \\
\bottomrule
\end{tabular}
\end{table}

\end{landscape}
\begin{landscape}

\begin{table}[htbp]
\centering
\caption{Predictive protocol per corruption type for the WRN-28-10, with columns as in Table~\ref{tab:predictive_baselines} and $n$ given for this model. The GTSRB block reports the converged checkpoint; the under-converged control is reported in Table~\ref{tab:predictive_wrn_ctrl}. Bold marks the best score per row and dataset block, excluding Rec and $\dstar_{\mathrm{all}}$.}
\label{tab:predictive_wrn}
\scriptsize
\setlength{\tabcolsep}{2.2pt}
\begin{tabular}{l r cccccccc r cccccccc}
\toprule
 & \multicolumn{9}{c}{GTSRB} & \multicolumn{9}{c}{CIFAR-100} \\
\cmidrule(lr){2-10}\cmidrule(lr){11-19}
Corruption & $n$ & $\dstar$ & MSP & Entr & Enrg & ODIN & Doct & Rec & $\dstar_{\mathrm{all}}$ & $n$ & $\dstar$ & MSP & Entr & Enrg & ODIN & Doct & Rec & $\dstar_{\mathrm{all}}$ \\
\midrule
Salt-and-Pepper & 3070 & \textbf{0.648} & 0.631 & 0.646 & 0.627 & 0.588 & 0.631 & $-$0.314 & 0.615 & 4601 & \textbf{0.374} & $-$0.026 & $-$0.033 & 0.039 & $-$0.160 & $-$0.026 & $-$0.126 & 0.374 \\
Gaussian        & 2525 & \textbf{0.607} & 0.578 & 0.587 & 0.559 & 0.515 & 0.578 & $-$0.283 & 0.614 & 4602 & \textbf{0.365} & $-$0.018 & $-$0.023 & 0.025 & $-$0.130 & $-$0.018 & $-$0.144 & 0.364 \\
Shot            & 1454 & \textbf{0.523} & 0.522 & 0.522 & 0.455 & 0.416 & 0.522 & $-$0.144 & 0.524 & 4600 & \textbf{0.360} & 0.008 & 0.003 & 0.064 & $-$0.124 & 0.008 & $-$0.130 & 0.360 \\
Fog             & 3475 & 0.356 & 0.352 & 0.352 & \textbf{0.370} & 0.350 & 0.352 & $-$0.152 & 0.419 & 4582 & \textbf{0.392} & 0.001 & $-$0.009 & 0.022 & $-$0.167 & 0.001 & $-$0.153 & 0.392 \\
Motion-Blur     & 918 & 0.353 & 0.387 & \textbf{0.391} & 0.328 & 0.304 & 0.387 & 0.058 & 0.362 & 4427 & \textbf{0.294} & 0.013 & 0.006 & 0.041 & $-$0.135 & 0.013 & 0.006 & 0.278 \\
Snow            & 1652 & \textbf{0.509} & 0.502 & 0.506 & 0.471 & 0.430 & 0.502 & $-$0.249 & 0.542 & 3990 & \textbf{0.428} & 0.066 & 0.057 & 0.178 & $-$0.095 & 0.065 & $-$0.094 & 0.472 \\
Spatter         & 590 & \textbf{0.568} & 0.436 & 0.439 & 0.468 & 0.375 & 0.436 & $-$0.456 & 0.460 & 2941 & \textbf{0.483} & 0.198 & 0.188 & 0.301 & $-$0.070 & 0.197 & $-$0.070 & 0.529 \\
Frost           & 2153 & \textbf{0.437} & 0.427 & 0.434 & 0.422 & 0.387 & 0.427 & $-$0.220 & 0.507 & 3822 & \textbf{0.445} & 0.086 & 0.076 & 0.144 & $-$0.117 & 0.086 & $-$0.077 & 0.485 \\
Brightness      & 754 & \textbf{0.450} & 0.442 & 0.442 & 0.402 & 0.368 & 0.443 & $-$0.035 & 0.387 & 2203 & \textbf{0.516} & 0.227 & 0.212 & 0.258 & $-$0.097 & 0.226 & 0.034 & 0.434 \\
\midrule
Aggregated      & 16591 & \textbf{0.283} & 0.269 & 0.270 & 0.258 & 0.236 & 0.269 & $-$0.112 & 0.344 & 35768 & \textbf{0.313} & 0.049 & 0.042 & 0.086 & $-$0.097 & 0.048 & $-$0.074 & 0.340 \\
\bottomrule
\end{tabular}
\end{table}

\begin{table}[htbp]
\centering
\caption{Predictive protocol per corruption type for the under-converged WRN-28-10 control on GTSRB (2 training epochs, Section~\ref{sec:experiments}), with columns as in Table~\ref{tab:predictive_baselines} and $n$ given for this model. Bold marks the best score per row, excluding Rec and $\dstar_{\mathrm{all}}$.}
\label{tab:predictive_wrn_ctrl}
\scriptsize
\setlength{\tabcolsep}{2.2pt}
\begin{tabular}{l r cccccccc}
\toprule
 & \multicolumn{9}{c}{GTSRB$^\dagger$} \\
\cmidrule(lr){2-10}
Corruption & $n$ & $\dstar$ & MSP & Entr & Enrg & ODIN & Doct & Rec & $\dstar_{\mathrm{all}}$ \\
\midrule
Salt-and-Pepper & 174 & \textbf{0.584} & 0.406 & 0.375 & 0.469 & 0.417 & 0.370 & 0.068 & 0.517 \\
Gaussian        & 177 & \textbf{0.721} & 0.450 & 0.307 & 0.345 & 0.405 & 0.319 & $-$0.139 & 0.638 \\
Shot            & 126 & \textbf{0.672} & 0.586 & 0.432 & 0.278 & 0.513 & 0.460 & $-$0.426 & 0.548 \\
Fog             & 220 & 0.196 & \textbf{0.386} & 0.327 & 0.254 & 0.359 & 0.352 & $-$0.384 & 0.210 \\
Motion-Blur     & 43 & \textbf{0.361} & $-$0.099 & $-$0.018 & 0.031 & $-$0.009 & $-$0.035 & 0.237 & 0.539 \\
Snow            & 209 & 0.523 & \textbf{0.572} & 0.518 & 0.442 & 0.561 & 0.523 & $-$0.390 & 0.432 \\
Spatter         & 82 & \textbf{0.391} & 0.289 & 0.155 & 0.072 & 0.197 & 0.186 & $-$0.289 & 0.617 \\
Frost           & 209 & 0.423 & \textbf{0.467} & 0.420 & 0.345 & 0.454 & 0.426 & $-$0.356 & 0.334 \\
Brightness      & 179 & 0.508 & \textbf{0.578} & 0.537 & 0.445 & 0.558 & 0.548 & $-$0.252 & 0.514 \\
\midrule
Aggregated      & 1419 & \textbf{0.282} & 0.268 & 0.213 & 0.132 & 0.247 & 0.227 & $-$0.171 & 0.341 \\
\bottomrule
\end{tabular}
\end{table}

\end{landscape}

\begin{landscape}

\begin{table}[htbp]
\centering
\caption{Concurrent protocol per corruption type for the $\beta$-VAE, with columns as in Table~\ref{tab:concurrent_averaged_with_rec} and $n$ given for this model. Bold marks the best score per row and dataset block, excluding Rec.}
\label{tab:concurrent_bvae}
\scriptsize
\setlength{\tabcolsep}{2.2pt}
\begin{tabular}{l r ccccccc r ccccccc}
\toprule
 & \multicolumn{8}{c}{GTSRB} & \multicolumn{8}{c}{CIFAR-100} \\
\cmidrule(lr){2-9}\cmidrule(lr){10-17}
Corruption & $n$ & $\dstar$ & MSP & Entr & Enrg & ODIN & Doct & Rec & $n$ & $\dstar$ & MSP & Entr & Enrg & ODIN & Doct & Rec \\
\midrule
Salt-and-Pepper & 30616 & 0.9111 & 0.9338 & \textbf{0.9373} & 0.9320 & 0.9277 & 0.9350 & 0.8769 & 34176 & 0.6167 & 0.6234 & 0.6154 & \textbf{0.6433} & 0.6081 & 0.6219 & 0.8362 \\
Gaussian        & 30616 & 0.9197 & 0.9365 & \textbf{0.9389} & 0.9318 & 0.9269 & 0.9373 & 0.8517 & 34176 & 0.6376 & 0.6330 & 0.6245 & \textbf{0.6551} & 0.6118 & 0.6317 & 0.8428 \\
Shot Noise      & 30616 & 0.9548 & \textbf{0.9614} & 0.9612 & 0.9358 & 0.9251 & \textbf{0.9614} & 0.8405 & 34176 & 0.6512 & 0.6386 & 0.6300 & \textbf{0.6840} & 0.5987 & 0.6378 & 0.7945 \\
Fog             & 19135 & 0.7043 & 0.7202 & \textbf{0.7208} & 0.6860 & 0.6737 & \textbf{0.7208} & 0.4203 & 21360 & \textbf{0.6537} & 0.6320 & 0.6309 & 0.6462 & 0.5519 & 0.6322 & 0.4303 \\
Motion Blur     & 19135 & 0.9175 & 0.9295 & \textbf{0.9303} & 0.8996 & 0.8853 & 0.9297 & 0.4047 & 21360 & \textbf{0.7322} & 0.6728 & 0.6690 & 0.6926 & 0.5389 & 0.6728 & 0.4375 \\
Snow            & 19135 & 0.8870 & 0.9008 & \textbf{0.9024} & 0.8812 & 0.8725 & 0.9013 & 0.5347 & 21360 & \textbf{0.7806} & 0.7447 & 0.7411 & 0.7550 & 0.6297 & 0.7449 & 0.4818 \\
Spatter         & 19135 & 0.9555 & 0.9588 & \textbf{0.9592} & 0.9113 & 0.8927 & 0.9588 & 0.4927 & 21360 & \textbf{0.8644} & 0.7986 & 0.7926 & 0.8237 & 0.5707 & 0.7988 & 0.5447 \\
Frost           & 19135 & 0.8866 & 0.9030 & \textbf{0.9074} & 0.8918 & 0.8799 & 0.9045 & 0.3847 & 21360 & \textbf{0.7530} & 0.6897 & 0.6871 & 0.7227 & 0.5376 & 0.6899 & 0.4005 \\
Brightness      & 19135 & 0.9375 & 0.9438 & \textbf{0.9449} & 0.9070 & 0.8942 & 0.9440 & 0.5146 & 21360 & \textbf{0.8427} & 0.7702 & 0.7655 & 0.7967 & 0.5947 & 0.7706 & 0.5101 \\
\midrule
Aggregated      & 206658 & 0.9096 & 0.9220 & \textbf{0.9242} & 0.9120 & 0.9038 & 0.9227 & 0.4835 & 230688 & 0.7130 & 0.6831 & 0.6757 & \textbf{0.7159} & 0.5938 & 0.6824 & 0.6356 \\
\bottomrule
\end{tabular}
\end{table}

\begin{table}[htbp]
\centering
\caption{Concurrent protocol per corruption type for the C-VAE, with columns as in Table~\ref{tab:concurrent_averaged_with_rec} and $n$ given for this model. Bold marks the best score per row and dataset block, excluding Rec.}
\label{tab:concurrent_bvae_contractive}
\scriptsize
\setlength{\tabcolsep}{2.2pt}
\begin{tabular}{l r ccccccc r ccccccc}
\toprule
 & \multicolumn{8}{c}{GTSRB} & \multicolumn{8}{c}{CIFAR-100} \\
\cmidrule(lr){2-9}\cmidrule(lr){10-17}
Corruption & $n$ & $\dstar$ & MSP & Entr & Enrg & ODIN & Doct & Rec & $n$ & $\dstar$ & MSP & Entr & Enrg & ODIN & Doct & Rec \\
\midrule
Salt-and-Pepper & 30608 & 0.9170 & 0.9379 & \textbf{0.9404} & 0.9357 & 0.9314 & 0.9386 & 0.8787 & 28640 & 0.3823 & 0.4309 & 0.4446 & \textbf{0.4755} & 0.4700 & 0.4332 & 0.8083 \\
Gaussian        & 30608 & 0.9205 & 0.9377 & \textbf{0.9396} & 0.9329 & 0.9281 & 0.9384 & 0.8503 & 28640 & 0.3868 & 0.4449 & 0.4555 & \textbf{0.4756} & 0.4683 & 0.4469 & 0.8224 \\
Shot Noise      & 30608 & 0.9592 & 0.9634 & \textbf{0.9636} & 0.9381 & 0.9278 & 0.9635 & 0.8456 & 28640 & 0.5293 & 0.5968 & \textbf{0.6086} & 0.5880 & 0.5867 & 0.6009 & 0.7830 \\
Fog             & 19130 & 0.7087 & 0.7327 & 0.7329 & 0.6912 & 0.6835 & \textbf{0.7331} & 0.4095 & 17900 & 0.6480 & 0.6704 & \textbf{0.6745} & 0.6405 & 0.6391 & 0.6731 & 0.4731 \\
Motion Blur     & 19130 & 0.9181 & 0.9326 & \textbf{0.9334} & 0.9043 & 0.8917 & 0.9328 & 0.4048 & 17900 & 0.7321 & 0.7303 & 0.7317 & 0.7018 & 0.6434 & \textbf{0.7330} & 0.5216 \\
Snow            & 19130 & 0.8822 & 0.9009 & \textbf{0.9034} & 0.8852 & 0.8784 & 0.9019 & 0.5335 & 17900 & 0.7496 & 0.7880 & \textbf{0.7934} & 0.7581 & 0.7657 & 0.7916 & 0.5889 \\
Spatter         & 19130 & 0.9548 & 0.9597 & \textbf{0.9600} & 0.9166 & 0.8986 & 0.9597 & 0.4677 & 17900 & 0.8181 & 0.8509 & 0.8477 & 0.7811 & 0.7946 & \textbf{0.8522} & 0.5237 \\
Frost           & 19130 & 0.8786 & 0.9016 & \textbf{0.9067} & 0.8969 & 0.8867 & 0.9032 & 0.3828 & 17900 & 0.7374 & 0.7456 & 0.7470 & 0.7290 & 0.6977 & \textbf{0.7478} & 0.4856 \\
Brightness      & 19130 & 0.9421 & 0.9469 & \textbf{0.9475} & 0.9118 & 0.8999 & 0.9470 & 0.5119 & 17900 & 0.7996 & 0.8216 & 0.8225 & 0.7703 & 0.7737 & \textbf{0.8232} & 0.6270 \\
\midrule
Aggregated      & 206604 & 0.9104 & 0.9246 & \textbf{0.9264} & 0.9139 & 0.9061 & 0.9251 & 0.4760 & 193320 & 0.5710 & 0.6069 & 0.6156 & \textbf{0.6163} & 0.5943 & 0.6097 & 0.6455 \\
\bottomrule
\end{tabular}
\end{table}

\end{landscape}

\begin{landscape}

\begin{table}[htbp]
\centering
\caption{Concurrent protocol per corruption type for the Swin-VAE, with columns as in Table~\ref{tab:concurrent_averaged_with_rec} and $n$ given for this model. Bold marks the best score per row and dataset block, excluding Rec.}
\label{tab:concurrent_swin}
\scriptsize
\setlength{\tabcolsep}{2.2pt}
\begin{tabular}{l r ccccccc r ccccccc}
\toprule
 & \multicolumn{8}{c}{GTSRB} & \multicolumn{8}{c}{CIFAR-100} \\
\cmidrule(lr){2-9}\cmidrule(lr){10-17}
Corruption & $n$ & $\dstar$ & MSP & Entr & Enrg & ODIN & Doct & Rec & $n$ & $\dstar$ & MSP & Entr & Enrg & ODIN & Doct & Rec \\
\midrule
Salt-and-Pepper & 30768 & 0.8880 & 0.9237 & \textbf{0.9260} & 0.9230 & 0.9232 & 0.9244 & 0.8798 & 32400 & 0.6741 & 0.7457 & 0.7453 & 0.7334 & 0.7294 & \textbf{0.7474} & 0.8403 \\
Gaussian        & 30768 & 0.8972 & 0.9277 & \textbf{0.9294} & 0.9246 & 0.9235 & 0.9282 & 0.8705 & 32400 & 0.6912 & 0.7568 & 0.7559 & 0.7508 & 0.7272 & \textbf{0.7588} & 0.8566 \\
Shot Noise      & 30768 & 0.9293 & 0.9438 & \textbf{0.9455} & 0.9280 & 0.9234 & 0.9439 & 0.8442 & 32400 & 0.7278 & 0.7847 & 0.7816 & 0.7815 & 0.7384 & \textbf{0.7861} & 0.8137 \\
Fog             & 19230 & 0.7055 & 0.7196 & \textbf{0.7205} & 0.6676 & 0.6705 & 0.7197 & 0.4141 & 20250 & \textbf{0.6619} & 0.6592 & 0.6534 & 0.6424 & 0.5676 & 0.6589 & 0.4952 \\
Motion Blur     & 19230 & 0.9284 & 0.9358 & \textbf{0.9377} & 0.9158 & 0.9072 & 0.9361 & 0.4080 & 20250 & \textbf{0.7518} & 0.7301 & 0.7239 & 0.7252 & 0.5950 & 0.7308 & 0.4536 \\
Snow            & 19230 & 0.8872 & 0.9100 & \textbf{0.9116} & 0.8952 & 0.8961 & 0.9104 & 0.5346 & 20250 & 0.7894 & 0.7964 & 0.7909 & 0.7792 & 0.7166 & \textbf{0.7969} & 0.4816 \\
Spatter         & 19230 & 0.9496 & 0.9519 & \textbf{0.9539} & 0.9237 & 0.9142 & 0.9519 & 0.5680 & 20250 & \textbf{0.8603} & 0.8523 & 0.8427 & 0.8322 & 0.7096 & 0.8521 & 0.5476 \\
Frost           & 19230 & 0.8866 & 0.9011 & \textbf{0.9028} & 0.8869 & 0.8769 & 0.9015 & 0.3587 & 20250 & \textbf{0.7634} & 0.7548 & 0.7487 & 0.7520 & 0.6604 & 0.7549 & 0.4444 \\
Brightness      & 19230 & 0.9471 & 0.9478 & \textbf{0.9504} & 0.9173 & 0.9098 & 0.9478 & 0.4980 & 20250 & \textbf{0.8315} & 0.8241 & 0.8141 & 0.8040 & 0.7057 & 0.8239 & 0.5191 \\
\midrule
Aggregated      & 207684 & 0.8972 & 0.9145 & \textbf{0.9177} & 0.9011 & 0.8967 & 0.9148 & 0.5470 & 218700 & 0.7464 & 0.7737 & 0.7700 & 0.7681 & 0.6960 & \textbf{0.7748} & 0.6223 \\
\bottomrule
\end{tabular}
\end{table}

\begin{table}[htbp]
\centering
\caption{Concurrent protocol per corruption type for the AE ($\beta=0$), with columns as in Table~\ref{tab:concurrent_averaged_with_rec} and $n$ given for this model. Bold marks the best score per row and dataset block, excluding Rec.}
\label{tab:concurrent_ae}
\scriptsize
\setlength{\tabcolsep}{2.2pt}
\begin{tabular}{l r ccccccc r ccccccc}
\toprule
 & \multicolumn{8}{c}{GTSRB} & \multicolumn{8}{c}{CIFAR-100} \\
\cmidrule(lr){2-9}\cmidrule(lr){10-17}
Corruption & $n$ & $\dstar$ & MSP & Entr & Enrg & ODIN & Doct & Rec & $n$ & $\dstar$ & MSP & Entr & Enrg & ODIN & Doct & Rec \\
\midrule
Salt-and-Pepper & 30584 & 0.9174 & 0.9392 & \textbf{0.9422} & 0.9354 & 0.9299 & 0.9403 & 0.8852 & 33808 & 0.6153 & 0.7089 & 0.7094 & 0.7080 & \textbf{0.7216} & 0.7100 & 0.8281 \\
Gaussian        & 30584 & 0.9228 & 0.9421 & \textbf{0.9448} & 0.9371 & 0.9309 & 0.9431 & 0.8629 & 33808 & 0.6363 & 0.7149 & 0.7156 & \textbf{0.7255} & 0.7146 & 0.7164 & 0.8329 \\
Shot Noise      & 30584 & 0.9562 & 0.9578 & \textbf{0.9582} & 0.9233 & 0.9039 & 0.9580 & 0.8442 & 33808 & 0.6753 & 0.7134 & 0.7095 & \textbf{0.7314} & 0.6728 & 0.7141 & 0.7895 \\
Fog             & 19115 & 0.6790 & 0.7124 & \textbf{0.7136} & 0.6861 & 0.6817 & 0.7132 & 0.4057 & 21130 & \textbf{0.6390} & 0.6188 & 0.6196 & 0.6256 & 0.5432 & 0.6194 & 0.4539 \\
Motion Blur     & 19115 & 0.9220 & 0.9377 & \textbf{0.9386} & 0.9091 & 0.8986 & 0.9380 & 0.3840 & 21130 & \textbf{0.7276} & 0.6383 & 0.6323 & 0.6546 & 0.4678 & 0.6384 & 0.4517 \\
Snow            & 19115 & 0.8725 & 0.8933 & \textbf{0.8963} & 0.8754 & 0.8689 & 0.8943 & 0.5332 & 21130 & \textbf{0.7682} & 0.7299 & 0.7260 & 0.7425 & 0.6026 & 0.7302 & 0.4698 \\
Spatter         & 19115 & 0.9557 & \textbf{0.9587} & 0.9584 & 0.8989 & 0.8776 & \textbf{0.9587} & 0.5077 & 21130 & \textbf{0.8551} & 0.7762 & 0.7686 & 0.8061 & 0.5331 & 0.7764 & 0.5411 \\
Frost           & 19115 & 0.8678 & 0.8929 & \textbf{0.8981} & 0.8839 & 0.8799 & 0.8945 & 0.4080 & 21130 & \textbf{0.7441} & 0.6726 & 0.6678 & 0.6969 & 0.5114 & 0.6726 & 0.3798 \\
Brightness      & 19115 & 0.9167 & 0.9297 & \textbf{0.9308} & 0.8966 & 0.8873 & 0.9300 & 0.5201 & 21130 & \textbf{0.8510} & 0.7637 & 0.7563 & 0.7947 & 0.5491 & 0.7639 & 0.4968 \\
\midrule
Aggregated      & 206442 & 0.9029 & 0.9229 & \textbf{0.9252} & 0.9142 & 0.9078 & 0.9236 & 0.4746 & 228204 & 0.7164 & 0.7256 & 0.7224 & \textbf{0.7476} & 0.6376 & 0.7263 & 0.6332 \\
\bottomrule
\end{tabular}
\end{table}

\end{landscape}

\begin{landscape}

\begin{table}[htbp]
\centering
\caption{Concurrent protocol per corruption type for the WRN-28-10, with columns as in Table~\ref{tab:concurrent_averaged_with_rec} and $n$ given for this model. The GTSRB block reports the converged checkpoint; the under-converged control is reported in Table~\ref{tab:concurrent_wrn_ctrl}. Bold marks the best score per row and dataset block, excluding Rec.}
\label{tab:concurrent_wrn}
\scriptsize
\setlength{\tabcolsep}{2.2pt}
\begin{tabular}{l r ccccccc r ccccccc}
\toprule
 & \multicolumn{8}{c}{GTSRB} & \multicolumn{8}{c}{CIFAR-100} \\
\cmidrule(lr){2-9}\cmidrule(lr){10-17}
Corruption & $n$ & $\dstar$ & MSP & Entr & Enrg & ODIN & Doct & Rec & $n$ & $\dstar$ & MSP & Entr & Enrg & ODIN & Doct & Rec \\
\midrule
Salt-and-Pepper & 30568 & 0.8752 & 0.9080 & 0.9124 & \textbf{0.9209} & 0.9146 & 0.9093 & 0.8227 & 36824 & 0.4619 & 0.5052 & 0.5060 & \textbf{0.6227} & 0.5072 & 0.5055 & 0.8293 \\
Gaussian        & 30568 & 0.8803 & 0.9170 & 0.9196 & \textbf{0.9263} & 0.9226 & 0.9177 & 0.8166 & 36824 & 0.5103 & 0.5237 & 0.5242 & \textbf{0.6467} & 0.5193 & 0.5240 & 0.8187 \\
Shot Noise      & 30568 & 0.8996 & 0.9328 & \textbf{0.9333} & 0.9217 & 0.9089 & 0.9330 & 0.8129 & 36824 & 0.5350 & 0.5501 & 0.5491 & \textbf{0.6699} & 0.5099 & 0.5503 & 0.7638 \\
Fog             & 19105 & 0.6625 & 0.6850 & \textbf{0.6860} & 0.6671 & 0.6503 & 0.6857 & 0.4363 & 23015 & \textbf{0.6931} & 0.6466 & 0.6431 & 0.6478 & 0.4357 & 0.6464 & 0.5176 \\
Motion Blur     & 19105 & 0.9153 & 0.9340 & \textbf{0.9350} & 0.9042 & 0.8916 & 0.9342 & 0.4174 & 23015 & \textbf{0.6991} & 0.6351 & 0.6333 & 0.6729 & 0.4810 & 0.6351 & 0.4681 \\
Snow            & 19105 & 0.8685 & 0.8986 & \textbf{0.9009} & 0.8844 & 0.8760 & 0.8992 & 0.5749 & 23015 & \textbf{0.7908} & 0.7313 & 0.7289 & 0.7583 & 0.5013 & 0.7314 & 0.4860 \\
Spatter         & 19105 & 0.9386 & 0.9547 & \textbf{0.9548} & 0.9178 & 0.8990 & \textbf{0.9548} & 0.5281 & 23015 & \textbf{0.8605} & 0.7930 & 0.7887 & 0.8252 & 0.4660 & 0.7931 & 0.5325 \\
Frost           & 19105 & 0.8264 & 0.8492 & \textbf{0.8529} & 0.8174 & 0.7768 & 0.8503 & 0.4209 & 23015 & \textbf{0.7602} & 0.6902 & 0.6880 & 0.7327 & 0.4884 & 0.6903 & 0.4288 \\
Brightness      & 19105 & 0.9193 & 0.9343 & \textbf{0.9353} & 0.9058 & 0.8939 & 0.9344 & 0.4705 & 23015 & \textbf{0.8711} & 0.7825 & 0.7767 & 0.8105 & 0.4597 & 0.7825 & 0.5441 \\
\midrule
Aggregated      & 206334 & 0.8707 & 0.9019 & \textbf{0.9042} & 0.8956 & 0.8842 & 0.9025 & 0.4951 & 248562 & 0.6289 & 0.6076 & 0.6057 & \textbf{0.7122} & 0.4949 & 0.6078 & 0.6483 \\
\bottomrule
\end{tabular}
\end{table}

\begin{table}[htbp]
\centering
\caption{Concurrent protocol per corruption type for the under-converged WRN-28-10 control on GTSRB (2 training epochs, Section~\ref{sec:experiments}), with columns as in Table~\ref{tab:concurrent_averaged_with_rec} and $n$ given for this model. Bold marks the best score per row, excluding Rec.}
\label{tab:concurrent_wrn_ctrl}
\scriptsize
\setlength{\tabcolsep}{2.2pt}
\begin{tabular}{l r ccccccc}
\toprule
 & \multicolumn{8}{c}{GTSRB$^\dagger$} \\
\cmidrule(lr){2-9}
Corruption & $n$ & $\dstar$ & MSP & Entr & Enrg & ODIN & Doct & Rec \\
\midrule
Salt-and-Pepper & 1784 & 0.6798 & 0.6756 & 0.7234 & \textbf{0.7865} & 0.7270 & 0.7064 & 0.7219 \\
Gaussian        & 1784 & 0.6679 & 0.6465 & 0.7341 & \textbf{0.7904} & 0.7217 & 0.7058 & 0.7804 \\
Shot Noise      & 1784 & 0.7367 & 0.7472 & 0.7823 & 0.7796 & \textbf{0.7890} & 0.7775 & 0.6196 \\
Fog             & 1115 & 0.6412 & 0.7481 & 0.7569 & 0.7442 & \textbf{0.7620} & 0.7538 & 0.3836 \\
Motion Blur     & 1115 & \textbf{0.8359} & 0.6250 & 0.6210 & 0.6455 & 0.6351 & 0.6164 & 0.5299 \\
Snow            & 1115 & 0.5483 & 0.6227 & 0.6473 & \textbf{0.6579} & 0.6576 & 0.6433 & 0.3626 \\
Spatter         & 1115 & \textbf{0.8147} & 0.7114 & 0.7498 & 0.7702 & 0.7436 & 0.7439 & 0.4583 \\
Frost           & 1115 & 0.5399 & 0.6165 & 0.6387 & 0.6456 & \textbf{0.6480} & 0.6359 & 0.2064 \\
Brightness      & 1115 & 0.6264 & 0.6939 & 0.6819 & \textbf{0.6965} & 0.6877 & 0.6842 & 0.3277 \\
\midrule
Aggregated      & 12042 & \textbf{0.6024} & 0.4859 & 0.5156 & 0.5671 & 0.5147 & 0.5034 & 0.5064 \\
\bottomrule
\end{tabular}
\end{table}
\end{landscape}

\begin{table}[H]
\centering
\caption{Per-level Spearman correlation between the mean $\dstar$ on the corrupted frame and the accuracy across the severity levels of each corruption type, per model. A negative value marks the rebound of Section~\ref{sec:res_concurrent}, in which the mean $\dstar$ rises as accuracy falls. WRN$^\dagger$ is the under-converged GTSRB control (Table~\ref{tab:concurrent_wrn_ctrl}). The \emph{Aggregated} row pools all corruption types.}
\label{tab:spearman_perlevel}
\scriptsize
\setlength{\tabcolsep}{6pt}
\begin{tabular}{l cccccc ccccc}
\toprule
 & \multicolumn{6}{c}{GTSRB} & \multicolumn{5}{c}{CIFAR-100} \\
\cmidrule(lr){2-7}\cmidrule(lr){8-12}
Corruption & $\beta$-VAE & Swin & AE & C-VAE & WRN & WRN$^\dagger$ & $\beta$-VAE & Swin & AE & C-VAE & WRN \\
\midrule
Salt-and-Pepper & 1.00 & 1.00 & 1.00 & 1.00 & 0.98 & 0.79 & $-$0.17 & $-$0.17 & $-$0.21 & $-$0.95 & $-$0.81 \\
Gaussian        & 1.00 & 1.00 & 1.00 & 1.00 & 0.93 & 0.95 & 0.23 & 0.21 & 0.79 & $-$0.82 & $-$0.45 \\
Shot            & 1.00 & 1.00 & 1.00 & 1.00 & 0.76 & 0.90 & 0.36 & 0.62 & 0.79 & $-$0.79 & $-$0.69 \\
Fog             & 1.00 & 1.00 & 1.00 & 1.00 & 0.90 & $-$0.45 & 1.00 & 0.90 & 0.70 & $-$0.10 & 0.70 \\
Motion-Blur     & 1.00 & 1.00 & 1.00 & 1.00 & 1.00 & $-$0.20 & 0.90 & 1.00 & 0.90 & 1.00 & 0.70 \\
Snow            & 0.90 & 0.90 & 1.00 & 0.90 & 1.00 & $-$0.60 & 1.00 & 1.00 & 1.00 & 1.00 & 1.00 \\
Spatter         & 0.70 & 1.00 & 0.70 & 0.70 & 0.60 & 0.40 & 1.00 & 1.00 & 1.00 & 1.00 & 1.00 \\
Frost           & 1.00 & 1.00 & 0.90 & 1.00 & 1.00 & $-$0.67 & 1.00 & 1.00 & 1.00 & 1.00 & 1.00 \\
Brightness      & 1.00 & 1.00 & 1.00 & 1.00 & 0.90 & $-$0.70 & 1.00 & 1.00 & 1.00 & 1.00 & 1.00 \\
\midrule
Aggregated      & 0.97 & 0.98 & 0.98 & 0.97 & 0.91 & 0.01 & 0.59 & 0.67 & 0.82 & $-$0.24 & $-$0.08 \\
\bottomrule
\end{tabular}
\end{table}

\begin{table}[H]
\centering
\caption{Top-2 implementation against the full minimum over all competing classes \eqref{eq:dstar}, evaluated offline on the correctly classified samples of the conservativity check. Ratio is $\dstar_{\mathrm{full}}/\dstar_{\mathrm{top2}}$ (at most one up to numerical noise); ``$<0.9$'' is the share of samples on which the full form lies more than $10\%$ below the top-2 value. Violation rate at $s=1$ and $s_{99}$ are measured against the line-search reference, as in Table~\ref{tab:ablation_radius}. The under-converged GTSRB control is omitted.}
\label{tab:top2_vs_full}
\scriptsize
\setlength{\tabcolsep}{3.5pt}
\begin{tabular}{l cc cc cc}
\toprule
 & \multicolumn{2}{c}{Ratio full/top-2} & \multicolumn{2}{c}{Violation rate (LS)} & \multicolumn{2}{c}{$s_{99}$ (LS)} \\
\cmidrule(lr){2-3}\cmidrule(lr){4-5}\cmidrule(lr){6-7}
Model & median & $<0.9$ & top-2 & full & top-2 & full \\
\midrule
\multicolumn{7}{l}{\textit{GTSRB}} \\
$\beta$-VAE      & 1.000 & 0.20 & 0.246 & 0.222 & 1.37 & 1.37 \\
Swin-VAE         & 1.000 & 0.20 & 0.552 & 0.463 & 1.55 & 1.53 \\
AE ($\beta{=}0$) & 1.000 & 0.26 & 0.355 & 0.270 & 1.41 & 1.39 \\
C-VAE            & 1.000 & 0.22 & 0.292 & 0.258 & 1.35 & 1.35 \\
WRN-28-10        & 0.999 & 0.31 & 0.173 & 0.147 & 1.34 & 1.30 \\
\midrule
\multicolumn{7}{l}{\textit{CIFAR-100}} \\
$\beta$-VAE      & 0.781 & 0.55 & 0.846 & 0.708 & 12.09 & 6.31 \\
Swin-VAE         & 1.000 & 0.39 & 0.796 & 0.673 & 6.34  & 4.40 \\
AE ($\beta{=}0$) & 0.743 & 0.56 & 0.854 & 0.717 & 15.82 & 5.80 \\
C-VAE            & 0.999 & 0.32 & 0.769 & 0.657 & 5.17  & 3.35 \\
WRN-28-10        & 0.821 & 0.54 & 0.786 & 0.631 & 21.05 & 8.37 \\
\bottomrule
\end{tabular}
\end{table}

\clearpage
\section{Algorithms}
\label{app:algorithms}

\begin{algorithm}[htbp]
\caption{Runtime $\dstar$ (Corrected Margin Gradient, top-2 form)}
\label{alg:dstar}
\begin{algorithmic}[1]
\Require Input $x_{0}$, encoder $\mathrm{enc}$, head $h$, $\varepsilon_{stab}$
\State $z \gets \mathrm{enc.encode}(x_{0})$ \Comment{Logits, one forward pass}
\State $\ell \gets h(z)$
\State $k \gets \argmax_{c}\ell_{c}$
\State $j \gets \argmax_{c\neq k}\ell_{c}$
\State $\gamma \gets \ell_{k}-\ell_{j}$
\State $g \gets \grad\big(\ell_{k}-\ell_{j}\big)$ \Comment{One backward pass of the scalar $\ell_k-\ell_j$}
\State \Return $\dstar \gets \gamma/(\norm{g}_{2}+\varepsilon_{stab})$, $k$
\end{algorithmic}
\end{algorithm}

\begin{algorithm}[H]
\caption{Conformal Calibration of $s$ and Online Monitor}
\label{alg:kalib}
\begin{algorithmic}[1]
\Require Dataset $\mathcal{D}$, level $\alpha$, budget $\varepsilon_{\mathrm{op}}$, adversarial reference $\mathcal{A}$
\Statex \textbf{Offline (Calibration):}
\State Split $\mathcal{D}$ disjointly into $\mathcal{D}_{\mathrm{cal}}$ and $\mathcal{D}_{\mathrm{test}}$
\State $\mathcal{R}\gets\emptyset$
\For{$x_{i}\in\mathcal{D}_{\mathrm{cal}}$ with correct classification}
  \State $\dstar(x_{i}),k\gets \text{Alg.}~\ref{alg:dstar}(x_{i})$
  \State $t^\mathcal{A} (x_{i})\gets \mathcal{A}(x_{i},k,\dots)$
  \If{$t^\mathcal{A}(x_{i})<\infty$}
     \State $\mathcal{R}\gets\mathcal{R}\cup\{\dstar(x_{i})/t^\mathcal{A}(x_{i})\}$ \Comment{Exclude right-censored samples}
  \EndIf
\EndFor
\State $n\gets\lvert\mathcal{R}\rvert$
\State $s\gets \Quantile_{\,\lceil(n+1)(1-\alpha)\rceil/n}(\mathcal{R})$
\Statex \textbf{Online (Runtime, Frame $x_{t}$):}
\State $\dstar\gets \text{Alg.}~\ref{alg:dstar}(x_{t})$
\State \Return $\textsc{alarm}\gets[\,\dstar/s<\varepsilon_{\mathrm{op}}\,]$, Score $\dstar/s$
\end{algorithmic}
\end{algorithm}

\clearpage
\bibliographystyle{unsrtnat}
\bibliography{references}

\end{document}